\documentclass[10pt,twocolumn,letterpaper]{article}

\usepackage[pagenumbers]{cvpr2027/cvpr} %

\definecolor{kpgreen}{rgb}{0.0,0.55,0.0}

\usepackage[normalem]{ulem}
\definecolor{coauthorgreen}{RGB}{0,115,60}
\definecolor{dhpurple}{HTML}{8B5CF6}

\DeclareRobustCommand{\green}[2]{%
  \ifvmode\ifinner\leavevmode\fi\fi%
  {\color{coauthorgreen}%
    \ifdefined\hypersetup\hypersetup{allcolors=coauthorgreen}\fi
    #1}%
  \if\relax\detokenize{#1}\relax\else
    \if\relax\detokenize{#2}\relax\else\space\fi
  \fi
  \sout{#2}%
}
\usepackage{float}
\usepackage{placeins}
\usepackage{tcolorbox}
\usepackage{tikz}
\usetikzlibrary{arrows.meta}
\usepackage{colortbl}  %
\newtcolorbox{observationbox}{
    colback=gray!10,
    colframe=gray!55,
    boxrule=0.5pt,
    arc=3pt,
    boxsep=4pt,
    left=3pt, right=3pt, top=1pt, bottom=1pt
}
\newtcolorbox{takeaway}{
    colback=gray!7,
    colframe=gray!50,
    boxrule=0.4pt,
    leftrule=2.5pt,
    arc=2pt,
    left=7pt, right=7pt, top=4pt, bottom=4pt,
    before skip=8pt, after skip=10pt,
    fontupper=\itshape
}

\definecolor{cvprblue}{rgb}{0.21,0.49,0.74}

\usepackage[pagebackref,breaklinks,colorlinks,allcolors=cvprblue]{hyperref}

\def\confName{CVPR}
\def\confYear{2027}

\title{The Jacobian Energy Deficit in Generative Modeling}

\author{Konpat Preechakul$^{1*}$\qquad
Jorge Diaz Chao$^{1*}$\qquad
Donghoon Ahn$^{1}$\\
Runqian Wang$^{1}$\qquad
A. Sophia Koepke$^{1,2,3}$\qquad
Nicolas Dufour$^{1,4}$\qquad
Alexei A. Efros$^{1}$\\[4pt]
{\small $^{1}$UC Berkeley\quad
$^{2}$Technical University of Munich, MCML\quad
$^{3}$University of T\"ubingen, T\"ubingen AI Center\quad
$^{4}$Kyutai}
}

\usepackage{etoc}
\newif\ifconfidentialreview
\confidentialreviewfalse
\begin{document}
\maketitle
\begingroup
\renewcommand{\thefootnote}{}
\footnotetext{$^{*}$Equal contribution.}
\endgroup
\etocdepthtag.toc{mtmain}

\begin{abstract}
Why are noise-to-image generative models hard to train? Why do the best ones need many sampling steps? Why does guidance help so much? We argue that these questions are connected through a single quantity, the \textbf{Jacobian Energy (JE)}, which measures how much the noise-to-image map stretches.
For a given noise, JE indicates how typical (close to the training set) the resulting image will be. 
Measured across many noises, a model's JE tracks how good the model is. JE rises when a model is trained for longer, made larger, sampled with more steps or guided. A model's JE also indicates how difficult one generative task is relative to another. 
The reason behind these connections is that generative modeling demands high JE. Turning a smooth, typically unimodal noise distribution into a multimodal data distribution demands a map that stretches sharply, such that nearby noises may need to map to very different images. 
The neural network that implements this map must meet that demand, but due to their smoothness bias, neural networks tend to prefer solutions with low JE. In other words, neural networks have a JE deficit, the difference between the JE the task demands and the JE the network supplies. This JE deficit applies to all push-forward generative models, and we observe it across one-step and multi-step diffusion, GANs, and Drifting models.
We demonstrate that one can reduce the JE deficit and improve generation by 1) choosing low-JE noises, which repairs broken images; 2) using models that supply more JE, which generate better images; and 3) using data that demands less JE, which is easier to generate. Finally, by estimating how much stretch a latent space demands, we can predict which latent spaces will give better FID before any generator is trained.

\end{abstract}

\section{Introduction}
\begin{figure}[!t]
    \setlength{\abovecaptionskip}{3pt}
    \centering
    \includegraphics[width=\columnwidth]{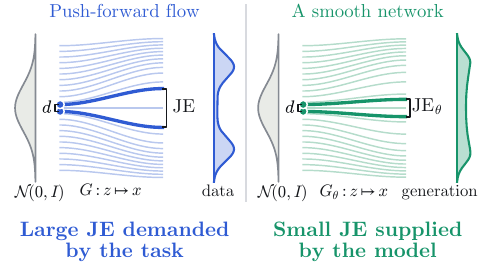}
    \caption{
    \textbf{The Jacobian Energy (JE) deficit.} Left, the push-forward map from noise to two modes must stretch sharply between them, so the JE the task demands is high there. Right, a smooth network supplies less JE and spreads its outputs into the gap between the modes. Our hypothesis is that a smaller deficit between the two gives better images.}
    \label{fig:lipschitz-paradox}
\end{figure}
\begin{figure*}[t]
    \centering
    \includegraphics[width=\textwidth]{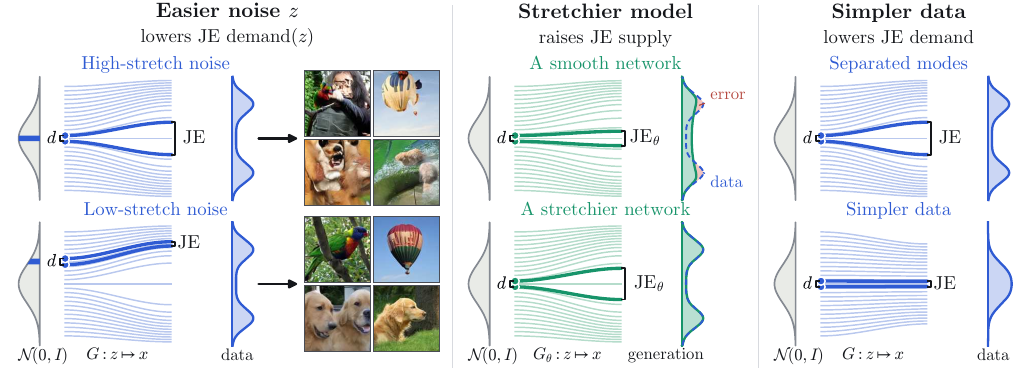}
    \caption{Picking the noise in a low-stretch area (\cref{sec:noise}), making the model stretch more (\cref{sec:models}) and constructing simpler data distributions (\cref{sec:tasks}) are three ways to improve generation. On the left, noises with high JE tend to generate broken images (top) and noises with lower JE tend to produce clean ones (bottom).}
    \label{fig:hypothesis-levers}
\end{figure*}

Why are generative models difficult to train? Why do the best generative models need multiple steps? Why has guidance been so crucial to generation quality? These are central questions for generative modeling, and they remain hard to answer. This paper offers a simple but surprisingly predictive quantity, the \textbf{Jacobian Energy (JE)}, that helps answer these questions and draws connections between many successful generative model designs.

Jacobian Energy matters because turning noise into real data is hard in a particular way. Noise is smooth and usually unimodal, because it must have a simple form that is easy to sample. Real data is highly multimodal and not always smooth. To turn a unimodal noise into a multimodal data distribution, the map must have rifts where nearby noises \textit{stretch} far apart (\cref{fig:lipschitz-paradox}, left), and JE measures this stretch. Generative models of this type, often called push-forward, therefore demand \textit{a large amount} of JE.

Neural networks, on the other hand, are expressive but tend to learn smooth functions first, a tendency called \textit{smoothness bias} that has been observed empirically and studied theoretically~\cite{rahaman2019spectral,xu2020frequency,tancik2020fourier,teney2024redshift}. Networks therefore prefer \textit{low} JE. We call the gap between the JE the task demands and the JE the network supplies (\cref{fig:lipschitz-paradox}, right) the Jacobian Energy deficit, and we propose that it explains the difficulty of learning generative models. 

In this paper, we study how the three ingredients of a generative model---the input noise, the model, and the data---affect image quality and how each can be changed to improve it, through the lens of the JE deficit (\cref{fig:hypothesis-levers}).

On the \textbf{input} side (\cref{sec:noise}), the deficit depends on whether the noise lies in a high-stretch region, which demands high JE. Choosing a noise in a smoother region demands less JE and so reduces the deficit. We show that selecting noises by JE trades diversity for image quality.

On the \textbf{model} side (\cref{sec:models}), real generative tasks demand high JE, so better models should supply more of it. We show that larger and longer-trained models generally have higher JE, and that inference tricks that improve image quality, such as more denoising steps, guidance and self-correction, raise JE as well.

On the \textbf{data} side (\cref{sec:tasks}), generation becomes harder when there are more modes to cover or when those modes are more sharply separated. First, a latent space where modes are less sharply separated should demand less JE. 
Based on this idea, we propose \textbf{path stretch}, which ranks generation FID before any generator is trained better than iFID does~\cite{xu2026ifid} across 20 autoencoders on the iFID leaderboard. Second, more specific class conditions narrow the set of modes the generator must cover. On ImageNet, finer conditions lower generator JE and improve FID, both for WordNet labels and for clusters of self-supervised features.

Taken together, JE gives one account of why noise selection, larger models, guidance and simpler data all improve generation. We support it with observations across several families of generative models and with controlled changes to the noise, the model and the data.

\begin{figure*}[t]
    \centering
    \includegraphics[width=\textwidth]{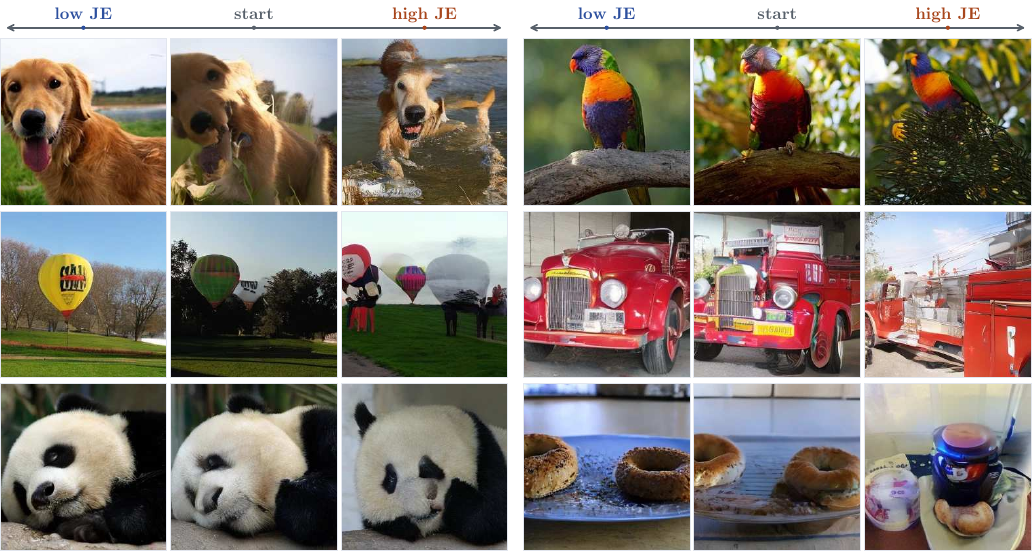}
    \caption{\textbf{Moving, in noise space, toward low JE repairs an image, and toward high JE breaks it.} Starting image in the middle from a random noise. The noise is then moved in small random steps toward lower JE (left image) or higher JE (right image). We show six classes for the Improved MeanFlow model (iMF-XL/2)~\cite{geng2025improved} with guidance (search details in \cref{sec:app-noise-search}).}
    \label{fig:headline}
\end{figure*}

\section{Background}

A push-forward generator is a map $G\colon z\mapsto x$ from simple source noise to an image. This covers diffusion models~\cite{ho2020denoising,song2021sde}, flow matching~\cite{lipman2023flow,liu2023rectified}, one-step models such as consistency, shortcut and MeanFlow models~\cite{song2023consistency,frans2025shortcut,geng2025improved}, GANs~\cite{goodfellow2014generative,brock2019biggan,hyun2025gat} and Drifting models~\cite{deng2026drifting}. Its Jacobian $J(z)=\partial G(z)/\partial z$ describes how a small change in the input moves the output. Jacobian Energy (JE) is the size of that change, defined below.

\subsection{How we measure Jacobian Energy}
\label{sec:measure-stretch}
At a fixed noise $z$, JE is the expected squared output change per coordinate when we nudge the input. With $d$ the output dimension and $\sigma_i$ the singular values of $J$, Hutchinson's trick~\cite{hutchinson1989stochastic} gives
\begin{equation}
\begin{aligned}
\label{eq:je}
\mathrm{JE}_G(z)
&= \frac{1}{d}\lVert J(z)\rVert_F^2
 = \frac{1}{d}\sum_i \sigma_i^2 \\
&\approx \frac{1}{dK}\sum_{k=1}^{K}
 \lVert v_k^\top J(z)\rVert_2^2,
\end{aligned}
\end{equation}
where each $v_k$ has independent random $\pm1$ entries. Each term is one backward pass. We use $K=8$ unless stated otherwise. This JE computation applies to inputs with identity covariance, such as standard Gaussian noise. \Cref{sec:app-drift-codes} gives the covariance-weighted form and applies it to Drifting models~\cite{deng2026drifting}, which take standard Gaussian noise and discrete codes with non-identity covariance.

\begin{figure}[t]
    \centering
    \includegraphics[width=\columnwidth,trim=0 8pt 0 8pt,clip]{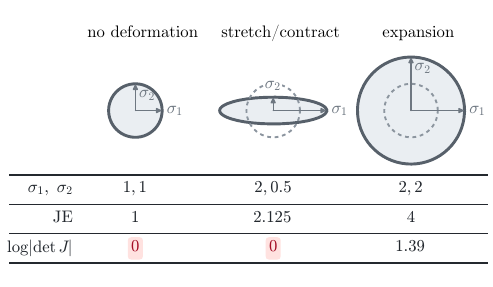}
    \caption{\textbf{JE captures both stretch and expansion}, while likelihood, $\log\lvert\det J\rvert$, only captures the expansion.}
    \label{fig:stretch-volume}
\end{figure}

Below, we also discuss other Jacobian-based quantities that are related to image quality.

\paragraph{Lipschitz constant.} The local Lipschitz constant is $\sigma_{\max}$, the largest stretch, while JE averages over every direction. They agree closely, more so for larger models, but JE correlates better with noise selection (\cref{sec:app-je-vs-lip}). 

\paragraph{Likelihood.} Most generative models are trained to maximize likelihood, so this is an obvious measure. For an invertible map, $\log p(x)=\log p(z)-\log\lvert\det J\rvert$, and $\log\lvert\det J\rvert=\sum_i\log\sigma_i$ is the local volume change. However, volume misses a stretch in one direction that is offset by a squeeze in another (\cref{fig:stretch-volume}). In practice JE and the local log-density both track how typical an image is, but they pick different noises: likelihood favors plain backgrounds, while JE does so much less (\cref{sec:app-lik-vs-je-images}, \cref{fig:plain-grid}).

\subsection{Generation needs high Jacobian Energy}\label{sec:generation}

To become real data, which has many modes, a continuous map from a unimodal Gaussian noise must pull apart noises that start close. Pulling a Gaussian onto separated modes is known to be hard~\cite{tanielian2020disconnected,issenhuth2023geometry}, and Salmona et al.~\cite{salmona2022pushforward} show that such a generator may need a very large Lipschitz constant; the same demand appears as large JE. Since this demand comes from the task of mapping noise to data itself, every push-forward generative model, regardless of type, inherits it. \Cref{fig:lipschitz-paradox} shows a two-mode example, where the noise at the middle undergoes the largest ``stretch''. The stretch grows as the modes move apart and overlap less. 
Natural images are thought to lie near a low-dimensional manifold~\cite{pope2021intrinsic}, and its modes are not fully separated, so the JE demanded is finite, but it is still large. 

\subsection{Networks tend to have low JE}\label{sec:low-je-bias}

Neural networks can represent sharp maps between inputs and outputs, but they are biased toward smooth ones. During training, they fit low frequencies first~\cite{rahaman2019spectral,xu2020frequency}, and without special input encodings they struggle to fit high-frequency detail~\cite{tancik2020fourier}. Even before training, ReLU networks overwhelmingly represent simple, low-frequency functions~\cite{teney2024redshift}. In diffusion models, smoothing the score function can lead the sampler to interpolate between training examples~\cite{chen2026smoothing}.

This bias works against generation. The task needs the map to stretch, while the network prefers not to. This difference is the \emph{Jacobian Energy deficit} (\cref{fig:lipschitz-paradox}). Iterative generators, such as diffusion~\cite{ho2020denoising,song2021sde} and energy-based models~\cite{du2019implicit}, spread the stretch over many small steps. A one-step generator must express all of it in a single network evaluation, so the deficit tends to be larger for one-step models. Graikos et al.\ find that better denoisers have larger top Jacobian eigenvalues, and that training them to respond more strongly along their own error direction improves FID~\cite{graikos2026spectral}.

\begin{figure*}[t]
    \centering
    \includegraphics[width=\textwidth]{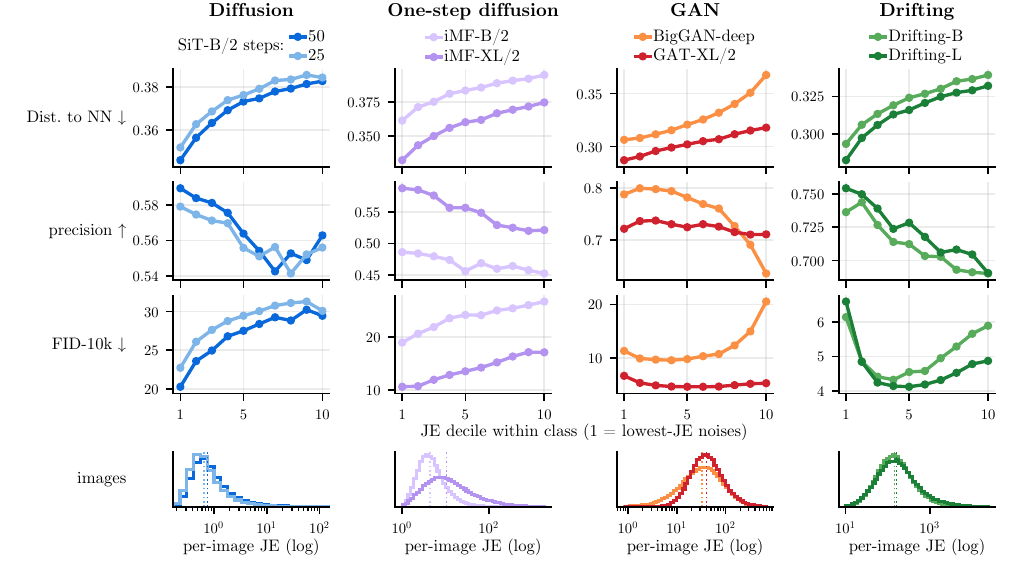}
    \caption{\textbf{Low JE picks images close to their nearest training image in every generator family.} Each line splits the noises of one generator into ten within-class deciles of JE (1 = lowest). The models are SiT~\cite{ma2024sit}, iMF~\cite{geng2025improved}, BigGAN-deep~\cite{brock2019biggan}, GAT~\cite{hyun2025gat}, and Drifting~\cite{deng2026drifting}. Rows show the mean distance to NN, precision, FID-10k per decile and the histogram of JE. All settings are unguided and untruncated. BigGAN-deep's JE is measured on pixels, and Drifting's jointly on the noise and its discrete codes (\cref{sec:measure-stretch}).}
    \label{fig:noise-selection-families}
\end{figure*}

\section{Low-JE noises produce better images}
\label{sec:noise}

Not all noises are equal. It is both effective and somewhat puzzling that one can simply pick a better noise and get a better image. GANs sample from a truncated normal (the so-called ``truncation trick'') to pick higher-probability images, which often look better~\cite{brock2019biggan}, normalizing flows sample at a lower temperature~\cite{kingma2018glow}, and diffusion models give better images from well-chosen seeds~\cite{xu2024goodseed}. Every noise comes from the same Gaussian, so why should the starting point matter so much? The JE deficit explains it naturally. \textbf{Noises that perform well are ones that demand less JE, and so have a lower JE deficit.} Truncated noises have lower JE, and they bring BigGAN's images closer to their nearest training images (\cref{sec:app-biggan-trunc}). For diffusion models, we can progressively move a noise toward lower JE to repair an image, and toward higher JE to break it (\cref{fig:headline}).

The same trend holds over a population of noises in every type of generative model we tried: seven generators from four families ranked by JE (\cref{fig:noise-selection-families}). 
\textbf{In every family, precision falls as JE rises}, so FID, which also rewards diversity, can be lowest in the middle deciles. \Cref{fig:app-extremes} in \cref{sec:app-extremes} shows examples from the lowest- and highest-JE noises for guided iMF-XL/2.
Precision counts each image as either inside or outside the data, so it is a coarse, noisy measure of a single image. We therefore measure how typical an image is directly, by its \textbf{DreamSim distance}~\cite{fu2023dreamsim} to the nearest training image. This distance rises steadily with JE in every family.

\begin{figure*}[t]
    \centering
    \edef\NoiseHeuristicsRowHeight{\the\dimexpr0.275\textwidth\relax}
    \renewcommand{\thesubfigure}{(\alph{subfigure})}
    \begin{subfigure}[t]{0.55\textwidth}
        \vspace{0pt}
        \phantomcaption\label{fig:noise-toy}
        \noindent\begin{minipage}[t]{12pt}
            \vspace{0pt}\raggedright\textbf{(a)}
        \end{minipage}%
        \begin{minipage}[t]{\dimexpr\linewidth-12pt\relax}
            \vspace{0pt}\raggedright
            \includegraphics[height=\NoiseHeuristicsRowHeight]{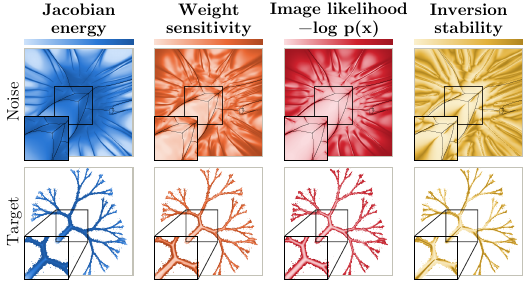}
        \end{minipage}
    \end{subfigure}\hfill
    \begin{subfigure}[t]{0.44\textwidth}
        \vspace{0pt}
        \phantomcaption\label{tab:noise-heuristics}\label{fig:noise-heuristics-bars}
        \noindent\begin{minipage}[t]{12pt}
            \vspace{0pt}\raggedright\textbf{(b)}
        \end{minipage}%
        \begin{minipage}[t]{\dimexpr\linewidth-12pt\relax}
            \vspace{0pt}\raggedright
            \includegraphics[height=\NoiseHeuristicsRowHeight]{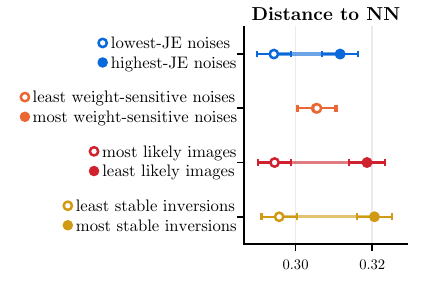}
        \end{minipage}
    \end{subfigure}
\caption{\textbf{(a)} \textbf{Visually comparing different measures.} On a tree-shaped distribution~\cite{karras2024autoguidance}. \textbf{(top) Noise space:} darker color means higher JE, larger weight sensitivity, lower likelihood or higher inversion stability. \textbf{(bottom) Target distribution.} For JE, weight sensitivity and likelihood, the darker samples lie along the outside of the branches. Inversion stability is also darker toward the outside of the branches, but less cleanly. On SiT-B/2, however, less stable inversions order noises as well as likelihood does (\cref{app:noise-heuristics-buckets}, \cref{fig:score-picks}). \textbf{(b)} \textbf{Comparing measures on guided SiT-B/2 on ImageNet-256} (details in \cref{app:noise-heuristics-buckets}). Each row ranks the noises within each class by each measure and shows how far the images of its lowest- and highest-ranked noises lie from the nearest training image. The wider the spread, the more strongly the measure separates typical from atypical images. JE, image likelihood and inversion stability separate them about equally well. Sample images for every measure are in \cref{fig:score-picks} (\cref{app:noise-heuristics-buckets}). Intervals are 95\% class-bootstrap.}
    \label{fig:noise-heuristics-comparison}
\end{figure*}

\paragraph{JE vs. other measures.} Many other measures from the literature can identify poor noises, such as disagreement between networks~\cite{kou2024bayesdiff}, disagreement between ODE solvers, which Kong et al.~\cite{kong2026erkguid} use to locate stiff sampling steps, late changes of the denoised estimate~\cite{aithal2024hallucinations}, local intrinsic dimension~\cite{sobieski2026lid}, image likelihood~\cite{karczewski2025cartoonists} and inversion stability~\cite{qi2024noises}. Most of them ask one question: how far does a sample move when something small changes? The change can be in the weights, in the solver, or in the noise. This suggests that generative models have inherent instabilities that one should avoid to get good image quality. 

We propose that several of these instabilities arise where the task demands high JE. Near a boundary between modes in noise space, the generator must map nearby noises to very different images (\cref{sec:low-je-bias}), so a slight change in the noise, the weights, or the solver can switch the output from one mode to another. When a generator supplies too little JE, it can produce implausible images between the modes (\cref{fig:lipschitz-paradox}). Selecting low-JE noises helps avoid these regions.

To see whether these measures flag the same noises, we first compare them on a tree-shaped distribution with known density~\cite{karras2024autoguidance}. High JE, high weight sensitivity and low likelihood all highlight the edges and forks of the branches (\cref{fig:noise-heuristics-comparison}a), although inversion stability picks out the edges less clearly. 
On SiT-B/2, however, these measures are about equally good at picking noises.
While Qi et al.~\cite{qi2024noises} find that more stable inversions give higher-quality images, we find that less stable inversions give more typical images.
Interestingly, images selected for high likelihood or low inversion stability often have plain backgrounds or little detail (\cref{fig:score-picks,fig:plain-grid}). Prior work also finds that high-likelihood images tend to be less detailed~\cite{karczewski2025cartoonists,karczewski2025devil}. Within classes, file size after WebP compression tends to decrease as likelihood rises or inversion stability falls, but correlates little with JE (\cref{sec:app-lik-vs-je-images}). Therefore, \textbf{JE differs from likelihood: it has far less bias toward simple images.}

\section{Good generators have high JE}
\label{sec:models}

What do better generators have in common? Larger models and longer
training, guidance and
correction~\cite{ho2022cfg,karras2024autoguidance,ahn2026correction},
more sampling steps, and truncation in
GANs~\cite{brock2019biggan} can all improve image quality.
We propose that they also help the generator supply the stretch
the task demands.

The previous section selected low-JE noises, whose more typical images suggest that they demand less JE. Here we keep the noises fixed and study model improvements. We find that better models generally supply more JE, consistent with closing the gap between the JE demanded by the task and the JE supplied by the generator.

\subsection{Larger models and longer training raise JE}

\begin{figure}[!t]
    \centering
    \captionsetup{skip=3pt}
    \includegraphics[width=\columnwidth]{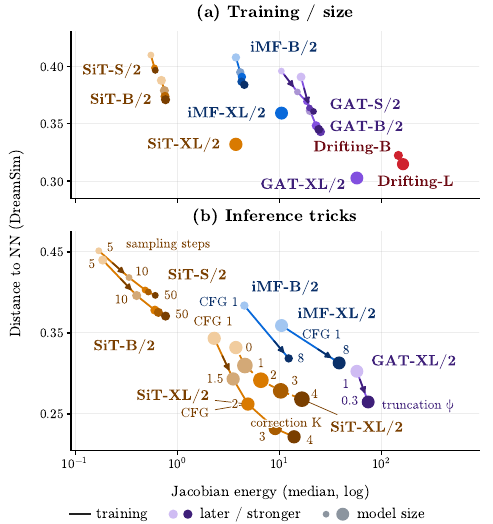}
    \caption{\textbf{Better generators stretch more.} Each dot is one generator, placed by its median JE (x) and by how close its images are to nearest neighbors (NN) from the training set (y, lower is closer). In the top panel, longer training and larger models increase JE and move images closer to the training set. In the bottom panel, inference tricks on the same weights (guidance, truncation, corrections, and more sampling steps) do the same, and the number beside each dot indicates its setting. Each dot uses 10{,}000 noises, 10 per class. Further details are in \cref{sec:app-fig6}.} 
    \label{fig:size-guidance}
\end{figure}

Larger models and longer training generally raise median JE while reducing DreamSim distance to the nearest training image (\cref{fig:size-guidance}). Increasing model size can also outperform training longer. After 500k updates, SiT-B/2 already has higher median JE than SiT-S/2 after 2M updates, with FID-10k of 35.2 versus 44.7.

These observations are consistent with the JE deficit discussed in \cref{sec:generation,sec:low-je-bias}. Mapping noise to a multimodal data distribution demands substantial stretch between modes. Networks are biased toward smooth maps, so they tend to supply less JE than the task demands early in training. As the model better matches the target data distribution, either by training longer or with more capacity, it tends to supply more of the demanded JE, narrowing the gap between demanded and supplied JE. This offers an explanation for why higher supplied JE accompanies more typical samples, as measured by lower DreamSim distance to the nearest training image.

\subsection{Guidance raises JE}
Diffusion models can improve sample quality through guidance~\cite{dhariwal2021classifier,ho2022cfg,ahn2024pag,karras2024autoguidance}, self-conditioning on a previous prediction~\cite{chen2022selfconditioning}, or a learned correction to the current prediction~\cite{ahn2026correction}. GANs can improve fidelity through truncation~\cite{brock2019biggan}. Similar to using larger models and longer training, these methods make generated samples more typical, so we would expect them to raise supplied JE as well.

And they do. Each of these methods raises supplied JE, potentially helping the generator supply stretch that the backbone model lacks for some noises. As classifier-free guidance (CFG) scale increases, JE rises while DreamSim distance~\cite{fu2023dreamsim} to the nearest training image falls, across model sizes and methods (\cref{fig:size-guidance}). Correction training~\cite{ahn2026correction} in diffusion models and the truncation trick~\cite{brock2019biggan} in GANs show the same pattern (\cref{fig:size-guidance}, bottom; settings in \cref{sec:app-fig6}).

\paragraph{CFG changes high-JE noises more.}
\Cref{fig:je-after-cfg-correlation} measures, for each noise, how much CFG changes the generated sample. The change grows with the noise's JE. High-JE noises likely lie near mode transitions, where generation demands the most JE and where CFG supplies extra stretch. 

\begin{figure*}
    \centering
    \includegraphics[width=\linewidth]{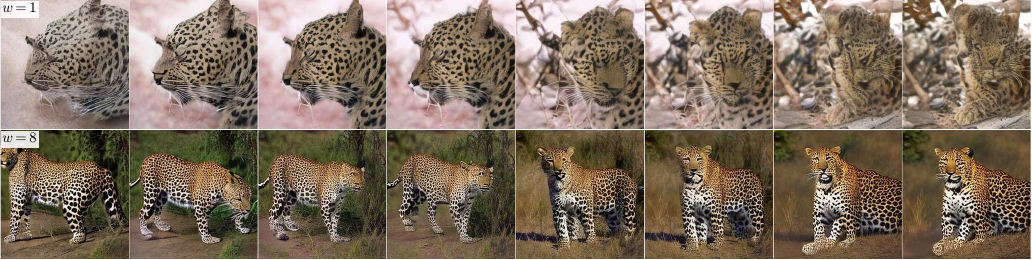}
    \caption{\textbf{CFG turns gradual interpolation into snapping.} Samples from SiT-B/2 along a spherical interpolation between two low-JE noises $z$. Without CFG (top), the samples morph gradually; with CFG (bottom), they snap between distinct, more realistic images.}
    \label{fig:noise-interpolation-cfg}
\end{figure*}

\begin{figure}
    \centering
    \includegraphics[width=\linewidth]{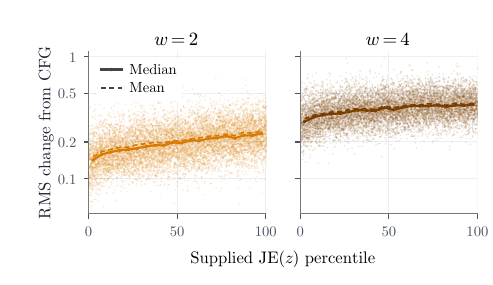}
    \vspace{-20pt}
    \caption{\textbf{CFG affects the final sample more at higher supplied JE.} The y-axis is the RMS change that CFG makes to the sample from the same noise $z$ and class, $\sqrt{\|x_{\mathrm{CFG}}(z)-x_{\mathrm{no\,CFG}}(z)\|^2/d}$. Setting: SiT-B/2, 10{,}000 noises, 20 equal-count bins.}
    \label{fig:je-after-cfg-correlation}
\end{figure}

Interpolation shows the qualitative effect of the higher JE that CFG supplies (\cref{fig:noise-interpolation-cfg}). Between two low-JE noises, the unguided samples morph gradually, as expected of a low-JE map, whereas the guided samples snap between distinct, more realistic images, as expected of a high-JE map.

\subsection{More sampling steps raise JE}

A one-step generator must build up the demanded stretch across its network layers in a single evaluation. A multi-step generator can also build it up across sampling steps. The Jacobians of successive updates multiply, so several moderate stretches can combine into a large one. This can help the generator express the sharp transitions in the data.

\Cref{fig:size-guidance} supports this explanation. With the SiT weights fixed, increasing sampling steps from 5 to 50 raises median JE while reducing DreamSim distance to the nearest training image. In particular, the highest-JE group benefits more from extra steps than the lowest-JE group in iMF-XL/2, Shortcut-XL, and SiT-B/2 (\cref{fig:app-steps}, \cref{sec:app-steps}), although all groups benefit from more sampling steps.

\section{Simpler tasks need lower JE}
\label{sec:tasks}

Which latent space makes a generator easier to train? Why does more specific conditioning help?
The task may demand more JE when there are more modes to cover and when those modes are more sharply separated.
Here, we show two things. First, we measure how sharply decoded images change along paths between neighbors in each latent space. We use this stretch as a proxy for mode separation. Higher stretch is associated with worse generation FID.
Second, more specific conditioning narrows the set of modes the generator has to cover, which should lower the JE demand. In our experiments, it lowers the generator's JE and improves FID.

\subsection{Smoother latent spaces are easier to generate}\label{sec:encoder}

\begin{figure*}[t]
  \centering
  \begin{minipage}[t]{\columnwidth}
    \vspace{0pt}
    \centering
    \parbox[c][2.82in][c]{\linewidth}{%
      \centering
      \includegraphics[width=\linewidth]{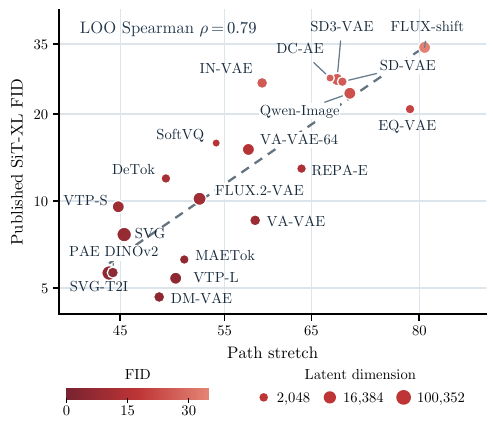}%
    }
    \caption{\textbf{Path stretch predicts generation FID.}
      20 autoencoders from the iFID leaderboard~\cite{xu2026ifid} with published FID for SiT-XL. The dashed line fits all 20 points. LOO Spearman $\rho$ compares predicted and observed SiT-XL FID, with each autoencoder held out in turn.}
    \label{fig:path-stretch-fid}
  \end{minipage}\hfill
  \begin{minipage}[t]{\columnwidth}
    \vspace{0pt}
    \centering
    \parbox[c][2.82in][c]{\linewidth}{%
      \noindent\begin{minipage}[t]{.07\linewidth}
        \vspace{0pt}\footnotesize\textbf{(a)}
      \end{minipage}%
      \begin{minipage}[t]{.93\linewidth}
        \vspace{0pt}\centering
        \begin{minipage}[t]{.48\linewidth}
          \vspace{0pt}\centering
          \includegraphics[width=\linewidth,trim=0bp 88bp 0bp 0bp,clip]{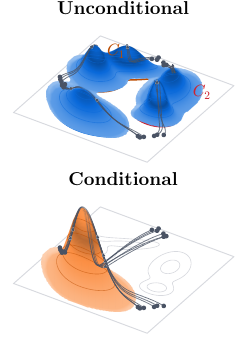}
        \end{minipage}\hfill
        \begin{minipage}[t]{.48\linewidth}
          \vspace{0pt}\centering
          \includegraphics[width=\linewidth,trim=0bp 0bp 0bp 80.48bp,clip]{figures/conditioning_density_flow_pair_3d.pdf}
        \end{minipage}
      \end{minipage}\par\vspace{4pt}
      \noindent\begin{minipage}[t]{.07\linewidth}
        \vspace{0pt}\footnotesize\textbf{(b)}
      \end{minipage}%
      \begin{minipage}[t]{.93\linewidth}
        \vspace{0pt}\centering
        \includegraphics[width=.85\linewidth]{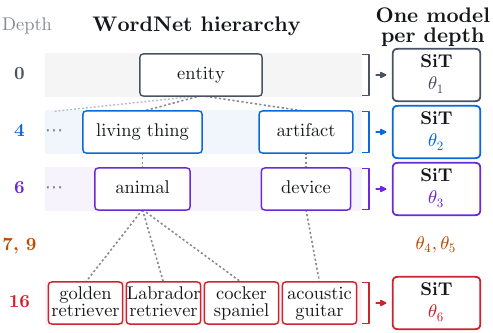}
      \end{minipage}
    }
    \caption{\textbf{WordNet conditioning narrows the modes to cover.}
      (a) Illustration of how a class condition restricts the target to a subset of modes.
      (b) Each selected depth defines the classes for an independently trained SiT. Depth 0 uses no class labels and depth 16 uses the ImageNet-1K classes.}
    \label{fig:wordnet-hierarchy}
    \label{fig:conditioning-density-concept}
  \end{minipage}
\end{figure*}

Natural images form groups of similar images, which we call modes, and latent spaces keep each mode together to different degrees. When nearby codes decode to different modes, the modes are sharply separated, which demands higher JE between them, where a smooth network tends to supply too little (\cref{fig:lipschitz-paradox}). We use the decoder's path stretch between encoded neighbors as a proxy for mode separation.

Let $\mathcal{F}=\phi\circ D$, where $D$ is the decoder and $\phi$ is the Inception feature map used by FID. For neighboring codes $z_0$ and $z_1$, take the straight path $z_t=(1-t)z_0+tz_1$ and its unit direction $u=(z_1-z_0)/\lVert z_1-z_0\rVert_2$. We define the \textbf{path stretch} and its median over neighboring pairs as
\begin{equation}
\label{eq:path-stretch}
\begin{aligned}
S(z_0,z_1)
&= \underbrace{\sqrt{dV}}_{\text{latent scale}}\,
   \overbrace{\int_0^1
   \underbrace{\lVert J_{\mathcal F}(z_t)u\rVert_2}_{\substack{\text{feature change per unit}\\\text{latent distance}}}\,dt}^{\text{average along the path}}, \\
\bar{S}
&= \operatorname{median}_{(z_0,z_1)} S(z_0,z_1),
\end{aligned}
\end{equation}
where $d$ is the latent dimension and $V$ is the average variance per coordinate. \textbf{The integral measures how far the decoded image moves in Inception feature space per unit of latent distance.} Multiplying by $\sqrt{dV}$ makes path stretch invariant to uniform rescaling of the latent codes.

StyleGAN's perceptual path length measures how much the image changes over a small step along a latent interpolation~\cite{karras2019stylegan}. It uses a weighted sum of \emph{squared} feature differences. Path stretch sums \emph{unsquared} feature distances along the decoded path. Measuring path stretch in DINOv2 features gives FID correlations comparable to Inception's for both SiT-B and SiT-XL (\cref{sec:app-normalized-path-stretch}).

\begin{figure*}[t]
    \centering
    \includegraphics[width=\textwidth]{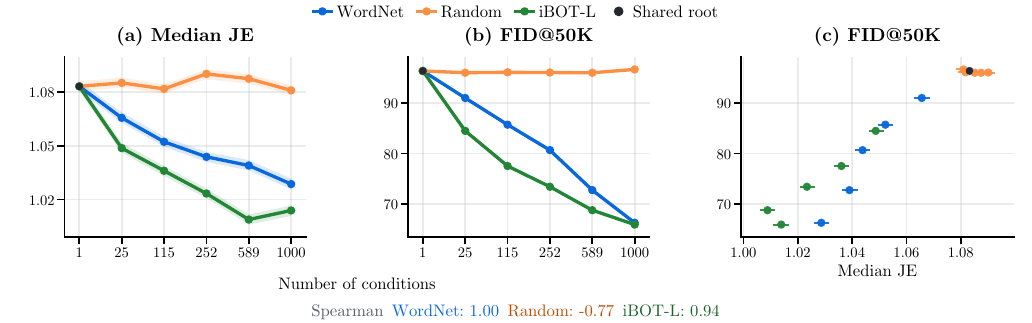}
    \caption{
        \textbf{A more specific condition lowers stretch and improves samples.}
        One SiT-S~\cite{ma2024sit} per WordNet label depth, compared with
        random label assignments (orange).
        Green curves use nested clusters of frozen iBOT features,
        matched to the same condition counts.
        All three curves share the unconditional depth-0 model (black). \Cref{sec:app-wordnet-details} gives the WordNet partitions, and \cref{sec:app-conditioning-representations} repeats the comparison with MAE, iBOT and DINOv2 clusters. The x-axis
        gives the number of conditions: 1, 25, 115, 252, 589 and 1000.
    }
    \label{fig:conditioning-endpoint-je}
\end{figure*}

\paragraph{Settings.} We study all 20 autoencoders on the iFID leaderboard~\cite{xu2026ifid} with published unguided FID for both SiT-B and SiT-XL on ImageNet-256. \Cref{sec:app-normalized-path-stretch} also reports the original 13-encoder subset of~\cite{xu2026ifid}.

\paragraph{Path stretch predicts generator FID.}
On these 20 autoencoders (\cref{fig:path-stretch-fid}), a predictor using $\bar{S}$ achieves leave-one-out Spearman correlations of $\mathbf{0.81}$ for SiT-B and $\mathbf{0.79}$ for SiT-XL, compared with $0.75$ and $0.76$ for iFID~\cite{xu2026ifid} on the same encoders (see the held-out comparison in \cref{sec:app-normalized-path-stretch}).

We also measured the \emph{all-direction} stretch at each point along the same paths, replacing $\lVert J_{\mathcal F}(z_t)u\rVert_2$ in \cref{eq:path-stretch} with $\lVert J_{\mathcal F}(z_t)\rVert_F/\sqrt{d}$. This predicts FID much worse than path stretch (\cref{sec:app-normalized-path-stretch}). One likely reason is that many of these directions point away from the data manifold~\cite{pope2021intrinsic}, probing regions that are not well supported. 

\paragraph{Decoder and generator JE are inversely related.}
Mapping noise to images demands a certain amount of JE (\cref{sec:generation}). In a latent diffusion model, the generator maps noise to latents and the decoder maps latents to pixels. If the decoder stretches more, the generator may need to supply less stretch. We measure the decoder's JE at encoded real images and the SiT-XL generator's JE at Gaussian inputs. Across the same 20 encoders, higher pixel decoder JE goes with lower generator JE (Spearman $-0.705$, or $-0.744$ after adjusting for published SiT-XL FID). For SiT-B, the corresponding correlations are $-0.714$ and $-0.741$. The inverse relationship also holds for Inception decoder JE and at latents generated by SiT-B (\cref{sec:app-repa-je}).

\subsection{Conditioning}
\label{sec:conditioning}
More specific conditioning can restrict the set of modes that a
generator must cover (\cref{fig:conditioning-density-concept}a).
This can reduce the JE demanded of the noise-to-data map.
To test this, we vary the granularity of the class labels for class-conditional generation on ImageNet-1K. At each selected depth of the WordNet hierarchy~\cite{miller1995wordnet}, we train a separate SiT-S model conditioned on the labels at that depth (\cref{fig:wordnet-hierarchy}b). The root corresponds to
unconditional generation, and the leaves correspond to standard
1,000-class ImageNet generation~\cite{peebles2023dit,ma2024sit}.
\Cref{sec:app-wordnet-details} describes how we construct the WordNet hierarchy, and \cref{sec:app-conditioning-representations} extends the same experiment to nested clusters of frozen self-supervised features (iBOT, MAE, and DINOv2).

As the WordNet labels become more specific, both median generator JE and FID decrease at every depth we test (blue curves in \cref{fig:conditioning-endpoint-je}a,b). The two measures rank the six models in the same order (Spearman $\rho=1.0$). Finer labels also leave fewer training images per class. Could this alone explain the improvement? To find out, we randomly shuffle the ImageNet labels among training images and repeat the class-conditional training at the same depths. This preserves the number of images in every class at every depth, but the labels no longer group similar images together. With shuffled labels, JE and FID stay nearly constant as the number of classes grows (orange curves in \cref{fig:conditioning-endpoint-je}a,b). The improvement thus depends on how the labels group images.

Image generators also use richer conditioning signals, including detailed captions~\cite{betker2023improving,krea-3,gutflaish2025fibo}, object layouts~\cite{ideogram,ai2026moss}, and pose or depth maps~\cite{zhang2023controlnet}. Our results suggest
that how much a conditioning signal helps is correlated with how much it lowers the generator's JE.

\section{Related work}

\paragraph{Lipschitz constants and multimodal data.} Pushing a Gaussian onto disconnected modes forces a large Lipschitz constant~\cite{tanielian2020disconnected,salmona2022pushforward,issenhuth2023geometry}. The same holds for diffusion flows, whose Lipschitz constant can grow exponentially as the noise level falls and the modes separate, which makes few-step distillation hard~\cite{gao2026flowdistill}. GAN practice instead regularizes toward smoothness. Weight clipping~\cite{arjovsky2017wasserstein} and spectral normalization~\cite{miyato2018spectral} constrain the discriminator, while gradient penalties encourage unit gradient norm at sampled points~\cite{gulrajani2017improved}. BigGAN also applies spectral normalization to the generator~\cite{brock2019biggan}. Jacobian clamping~\cite{odena2018conditioning} penalizes local stretch outside a target range, and path-length regularization~\cite{karras2020stylegan} encourages more uniform stretch. This is the opposite of what these results and our argument call for. A generator of multimodal data needs to be sharp, not regularized to be smooth. We connect this theory to practice. We measure demanded stretch in modern generators of every kind and use it to explain which practices help or hurt.

\paragraph{Noise selection.} Choosing good noises improves samples in both GANs and diffusion models. BigGAN's truncation trick samples noise from a truncated normal~\cite{brock2019biggan}. Closest to our measure, polarity sampling reweights GAN noises by a Jacobian quantity, the generator's local volume change raised to a power: a negative power favors the modes, and a power of one recovers MaGNET, which samples uniformly over the learned manifold~\cite{humayun2022polarity,humayun2022magnet}. In diffusion models, some seeds give better images across many prompts~\cite{xu2024goodseed}, a small network can learn to turn a random noise into a better one~\cite{zhou2025golden}, and the noise can be optimized directly against a reward~\cite{tang2024dno}. Good noises are also found by inversion stability~\cite{qi2024noises}, although in our measurements on guided SiT-B/2 the most stable inversions give the least typical images, with the worst FID and precision (\cref{app:noise-heuristics-buckets}). Local intrinsic dimension flags and corrects hallucinated samples~\cite{sobieski2026lid}. Sample density is also a poor guide: the highest-density samples look cartoon-like or blurry~\cite{karczewski2025cartoonists}. Uncertainty or trajectory variance flags failed samples~\cite{kou2024bayesdiff,jazbec2025generative,aithal2024hallucinations}. Many of these measures flag the same between-mode noises (\cref{tab:noise-heuristics}). We do not propose a new selector. We give one reason why they work, namely that good noises lie in low-JE basins, away from the decision bands between modes.

\paragraph{Diffusion guidance.} Guidance is one of the most effective ways to improve diffusion samples. Classifier-free guidance (CFG)~\cite{ho2022cfg} amplifies the difference between the conditional and unconditional predictions. Other methods perturb attention~\cite{ahn2024pag}, smooth attention energies~\cite{hong2024smoothed} or guide with a weaker model~\cite{karras2024autoguidance}, and refinements restrict guidance to part of the trajectory~\cite{kynkaanniemi2024interval} or reduce off-manifold drift~\cite{chung2024cfgpp} and oversaturation~\cite{sadat2025apg}. Why guidance helps so much is usually explained through scores, likelihood, or manifold geometry. We offer a different explanation (\cref{sec:models}): guidance supplies the JE a smooth network lacks, and acts most strongly on noises that demand the most JE.

\section{Conclusion}
We propose the JE deficit as one source of difficulty in generative modeling, without claiming that it explains all failures. Our experiments support this interpretation but do not directly measure the JE demanded by real data or establish that increasing JE alone improves generation. Evaluation focuses on ImageNet, and selecting low-JE noises trades diversity for fidelity. 

More broadly, our findings highlight Jacobian Energy as a way to
study how the behavior of a generative model depends on both its
design and the structure of the data. We hope this perspective will
inform how future generative models are designed and evaluated.

\section{Acknowledgments}

We thank the BAIR Computer Vision group who helped hear and refine our arguments. This work was partially supported by ONR MURI, NSF IIS-2403305, Howard Friesen Endowed Chair, BMFTR (FKZ: 16IS24060), and the DFG (SFB 1233, project number: 276693517).  

\section*{LLM Usage Statement}
We used ChatGPT and Claude to run selected experiments, debug
experimental code, identify relevant prior work, draft portions
of the manuscript, correct grammar and refine wording, and create
selected figures. The authors reviewed the reported results.

\FloatBarrier
{\small
\bibliography{arxiv}
}
\clearpage
\appendix
\crefalias{section}{appendix}\crefalias{subsection}{appendix}\crefalias{subsubsection}{appendix}
\makeatletter\g@addto@macro\@doclearpage{\global\vsize\@colht\global\@colroom\@colht}\makeatother
\raggedbottom   %
\makeatletter\setlength{\@fptop}{0pt}\setlength{\@dblfptop}{0pt}\makeatother

\etocdepthtag.toc{mtappendix}
\etocsettagdepth{mtmain}{none}
\etocsettagdepth{mtappendix}{subsection}
\etocsettocstyle{\section*{Appendix contents}}{}
\tableofcontents

\clearpage
\section{Measurement and derivations}
\label{sec:app-methods}

This section gives the derivations behind the measurements in the main text.

\subsection{Parameterization and endpoint error}\label{sec:app-param}

Our hypothesis concerns the generator $G: z \mapsto x$, the map from noise to image. A diffusion network may be trained to predict the clean image, the velocity or the noise. 
For image-like data, the velocity and noise targets have Jacobian energies that diverge near the end of sampling, which might seem to tie the hypothesis to the choice of target. 
We show that this divergence is only a change of units. Converted to the endpoint, which is what ends up in the image, it cancels. So whatever the network predicts, each sampling step pushes the sample off course by no more than the network's endpoint error.

\paragraph{Setting.}
Time runs from noise at $t=0$ to data at $t=1$ along the linear path from $z \sim \mathcal N(0,I)$ to an image $x_1$,
\begin{equation}
x_t = t\,x_1 + (1-t)\,z .
\label{eq:param-path}
\end{equation}
At a noisy point $x_t$, the ideal endpoint guess is the average clean image consistent with it, $x_1^*(x_t) = \mathbb E[x_1 \mid x_t]$. The ideal velocity covers the remaining distance in the remaining time,
\begin{equation}
v^*(x_t) = \frac{x_1^*(x_t) - x_t}{1-t} .
\label{eq:param-velocity}
\end{equation}
Likewise, the ideal noise prediction is the average noise consistent with $x_t$; by \cref{eq:param-path},
\begin{equation}
\varepsilon^*(x_t) = \mathbb E[z \mid x_t] = \frac{x_t - t\,x_1^*(x_t)}{1-t} .
\label{eq:param-noise}
\end{equation}
The endpoint error is $\delta x_1(x_t) = \hat x_1(x_t) - x_1^*(x_t)$, where $\hat x_1(x_t)$ is the network's endpoint guess at $x_t$ and $x_1^*(x_t)$ is the ideal one. Correspondingly, the velocity error is $\delta v(x_t) = \hat v(x_t) - v^*(x_t)$, and the noise error is $\delta\varepsilon(x_t) = \hat\varepsilon(x_t) - \varepsilon^*(x_t)$

\paragraph{Every target can be read as an endpoint.}
What reaches the image is the endpoint, so we express every target and its error in endpoint units. 
In the table below, each parameterization is shown with its target, the target's Jacobian ($J = \partial x_1^*/\partial x_t$), the endpoint it implies, and the corresponding endpoint error (each derived in \cref{sec:app-param-rows}). The last is the quantity we care about most, since it is the error observed in the output space.

\begin{center}
\footnotesize
\setlength{\tabcolsep}{3.6pt}
\renewcommand{\arraystretch}{1.6}
\begin{tabular}{@{}lllll@{}}
\toprule
Predicts & Target & Jacobian & Endpoint & Endpoint error \\
\midrule
Endpoint & $x_1^*$ & $J$ & $\hat x_1$ & $\delta x_1$ \\[2pt]
Velocity & $\dfrac{x_1^* - x_t}{1-t}$ & $\dfrac{J - I}{1-t}$ & $x_t + (1-t)\,\hat v$ & $(1-t)\,\delta v$ \; Eq.~\eqref{eq:param-dv} \\[6pt]
Noise & $\dfrac{x_t - t\,x_1^*}{1-t}$ & $\dfrac{I - t\,J}{1-t}$ & $\dfrac{x_t - (1-t)\,\hat\varepsilon}{t}$ & $-\dfrac{1-t}{t}\,\delta\varepsilon$ \; Eq.~\eqref{eq:param-deps} \\[3pt]
\bottomrule
\end{tabular}
\end{center}

The Jacobians of the velocity and noise targets are ill-behaved: both grow like $1/(1-t)$. This may seem concerning, since we posit that a target's Jacobian correlates with the model's prediction error, which here could be enormous. However, while the prediction error in their own parameterization may be enormous, their effective error in endpoint space (such as pixels) is multiplied by $1-t$, which cancels the blow-up. The same holds for each sampling step. An Euler step of size $h$ is
\begin{equation}
\hat x_{t+h}(x_t) = x_t + h\,\hat v(x_t) = (1-\lambda)\,x_t + \lambda\,\hat x_1(x_t) ,
\label{eq:param-step}
\end{equation}
with $\lambda = h/(1-t)$. Each step thus takes the share $\lambda \le 1$ of the endpoint prediction and adds the same share of the endpoint error, $\lambda\,\delta x_1$, to the state.

\subsubsection{Deriving the rows of the parameterization table}\label{sec:app-param-rows}

Differentiating \cref{eq:param-velocity,eq:param-noise} in $x_t$ gives the Jacobians. For the endpoint error, we take three steps: solve the ideal target for the endpoint, write the same with the network's prediction, and subtract the two. The terms in $x_t$ cancel, and what remains is the network's own error times a factor that depends only on $t$: by definition, $\delta x_1 = \hat x_1 - x_1^*$, $\delta v = \hat v - v^*$ and $\delta\varepsilon = \hat\varepsilon - \varepsilon^*$.

\textbf{Velocity.} Solving \cref{eq:param-velocity} for the endpoint,
\begin{equation}
\begin{aligned}
\text{ideal:} &\quad x_1^* = x_t + (1-t)\,v^* ,\\
\text{network:} &\quad \hat x_1 = x_t + (1-t)\,\hat v ,\\
\text{subtract:} &\quad \delta x_1 = (1-t)\,(\hat v - v^*) = (1-t)\,\delta v .
\end{aligned}
\label{eq:param-dv}
\end{equation}

\textbf{Noise.} Solving \cref{eq:param-noise} for the endpoint,
\begin{equation}
\begin{aligned}
\text{ideal:} &\quad x_1^* = \tfrac{1}{t}\bigl(x_t - (1-t)\,\varepsilon^*\bigr) ,\\
\text{network:} &\quad \hat x_1 = \tfrac{1}{t}\bigl(x_t - (1-t)\,\hat\varepsilon\bigr) ,\\
\text{subtract:} &\quad \delta x_1 = -\tfrac{1-t}{t}\,(\hat\varepsilon - \varepsilon^*) = -\tfrac{1-t}{t}\,\delta\varepsilon .
\end{aligned}
\label{eq:param-deps}
\end{equation}
This factor is large near $t = 0$, but a step adds only $\lambda\,\delta x_1 = -\tfrac{h}{t}\,\delta\varepsilon$, and a step taken at time $t$ has $h \le t$.

\section{Noise selection and typicality}
\label{sec:app-noise}

This section compares Jacobian energy with the other ways to score a noise that appear in the literature, then offers another interpretation of JE from the model's learning perspective.

We first compare JE with two closely related measures, the Lipschitz constant and likelihood, on the one-step iMF-XL/2 (\cref{sec:app-je-vs-lip}), then with every measure of \cref{fig:noise-heuristics-comparison}(b), including weight sensitivity and inversion stability, on the multi-step SiT-B/2 (\cref{app:noise-heuristics-buckets}), and show the images each measure picks (\cref{fig:score-picks}), how likelihood and JE differ (\cref{sec:app-lik-vs-je-images}) and the extremes of JE (\cref{sec:app-extremes}).

Second, we motivate JE another way. Assuming that a residual network's map starts close to the identity, the stretch training had to add is JE$_\Delta$, and it ranks noises almost exactly as JE does (\cref{sec:app-je-delta}).

Beyond comparing measures, the rest of the section covers how to search for low-JE noises (\cref{sec:app-noise-search}) and what changes for generators that take more than one random input (\cref{sec:app-drift-codes}). Details of how we train the flows on the tree close the section (\cref{sec:app-toy}).

\subsection{JE vs.\ closely related measures}\label{sec:app-je-lip-lik}\label{sec:app-je-vs-lip}
\begin{figure*}[!tp]
    \centering
    \includegraphics[width=\textwidth]{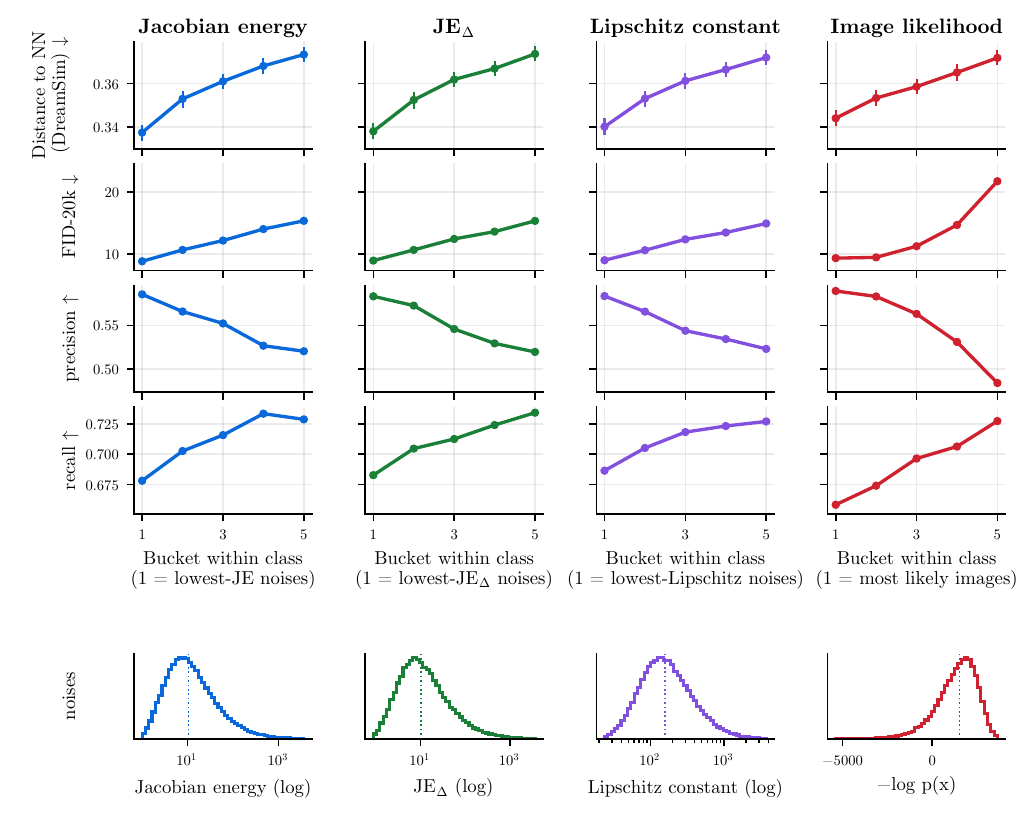}
    \caption{\textbf{On one-step iMF-XL/2, JE, JE$_\Delta$ and the Lipschitz constant sort noises alike, and likelihood bends differently.} The layout of \cref{fig:noise-heuristics-buckets}, for one-step iMF-XL/2 on 100{,}000 noises (100 per class). Each column is one measure, with five buckets formed within class. Bucket 1 holds the lowest-JE, lowest-JE$_\Delta$ and lowest-Lipschitz noises and the most likely images. From the best to the worst JE bucket, the distance to the nearest training image rises from 0.337 to 0.373 and FID-20k from 8.8 to 15.4, and JE$_\Delta$ and the Lipschitz constant move the same way. Likelihood's best two buckets tie (FID-20k 9.3 and 9.4) and its worst reaches 21.8. Rows give distance to NN (DreamSim) with 95\% class-bootstrap intervals, then FID on the 20{,}000 images of each bucket (FID-20k), precision and recall ($k=3$ nearest neighbors), as point estimates, and the histogram of scores with its median dotted.}
    \label{fig:imfxl-score-buckets}
\end{figure*}

Two closely related measures also describe how a map treats a noise. The Lipschitz constant is the stretch in the worst single direction, and likelihood measures the change of volume. JE sums the stretch over all directions. We compare the three on one-step iMF-XL/2 (\cref{fig:imfxl-score-buckets}); \cref{app:noise-heuristics-buckets} repeats the comparison on SiT-B/2 with every measure of \cref{fig:noise-heuristics-comparison}(b).
\paragraph{Setup.} Released iMF-XL/2, one step, no guidance, 1{,}000 classes $\times$ 100 noises, the same noises and DreamSim distances as \cref{sec:noise}. The map is the full one-step map in the 4{,}096-dimensional latent, $x = z - u_\theta(z; c)$, so this is not a pixel-space likelihood. JE$_\Delta$ (the energy of $J - I$, derived in \cref{sec:app-je-delta}) is estimated with 8 input Rademacher probes (forward-mode products). The score is $\log p(z) - \log\lvert\det J\rvert$. The log-determinant is estimated as $\mathrm{Re}\,\mathrm{tr}\log J$ with 8 input Rademacher probes and 16 Arnoldi steps per probe (forward-mode products only). JE uses its own estimator, 8 output Rademacher probes (backward-mode products). The score is local. If the map folds, the true density sums over every noise that lands on the same output, and we do not compute that sum. So it is an approximate local change-of-volume score, not a certified likelihood. For the Lipschitz constant $\sigma_{\max}(z)=\|J(z)\|_2$ we run 16 steps of power iteration on the same noises, for iMF-XL/2 and four more generators.

\paragraph{Measuring the Lipschitz constant.} For each noise we estimate the local Lipschitz constant $\sigma_{\max}(J)$, the largest singular value of the Jacobian of the same noise-to-latent map that JE measures, by power iteration on $J^\top J$. Starting from a random unit direction $v$, each iteration computes $u = Jv/\lVert Jv\rVert$ with one forward-mode product and then $v \leftarrow J^\top u/\lVert J^\top u\rVert$ with one backward-mode product, and $\lVert J^\top u\rVert$ is the estimate. We run 16 iterations. Every estimate is a lower bound that increases toward $\sigma_{\max}$, so we record its value at 8 iterations divided by the final value as a per-noise check of convergence.

\paragraph{Cost.} JE is cheaper to compute than the Lipschitz constant, because its probes run in one batch while power iteration for $\sigma_{\max}$ runs one step after another.

\paragraph{Selection.} Keeping, within each class, the 10\% of noises that each measure ranks best, on iMF-XL/2 the best 10\% by JE land at a distance of 0.332 from the nearest training image, by JE$_\Delta$ 0.333, by the Lipschitz constant 0.335 and by likelihood 0.340, against 0.359 for all noises. Paired within classes, JE beats the Lipschitz constant by 0.003 (95\% CI 0.002 to 0.004) and likelihood by 0.008 (0.006 to 0.011). On the other generators JE beats the Lipschitz constant for iMF-B/2 (by 0.004) and for guided iMF-XL/2 (by 0.003), ties it for guided iMF-B/2, and is marginally ahead for BigGAN-deep (by 0.001). \Cref{fig:imfxl-score-buckets} splits the same noises into five buckets within each class, with FID, precision and recall: JE, JE$_\Delta$ and the Lipschitz constant behave alike, while likelihood bends differently.

\paragraph{Correlation.} Within a class, JE correlates with the distance to the nearest training image at Spearman 0.17, averaged over classes. JE$_\Delta$ gives 0.17, the Lipschitz constant 0.15 and the negative log-density 0.12. Pooled over all classes the values change (JE 0.25, negative log-density $-0.05$) because classes differ, so we report the within-class ones. With 100 noises per class, one class's value has a standard error of about 0.10, which accounts for most of the spread between classes. Per noise, JE and the Lipschitz constant agree closely, with Spearman 0.90 for iMF-B/2 and 0.95 for iMF-XL/2, and higher with guidance.

\subsection{Every measure by bucket on SiT-B/2}
\label{app:noise-heuristics-buckets}
Here the model is SiT-B/2 (CFG 2, 20 Euler steps), as in \cref{fig:noise-heuristics-comparison}(b), and each measure's buckets are also judged by FID, precision and recall. Inversion instability and log likelihood agree closely at the level of individual samples. Across the 1{,}000 classes, the median within-class Spearman correlation is $0.88$, and their top fifths share $75\%$ of their images on average.

\begin{figure*}[!tp]
    \centering
    \includegraphics[width=\textwidth]{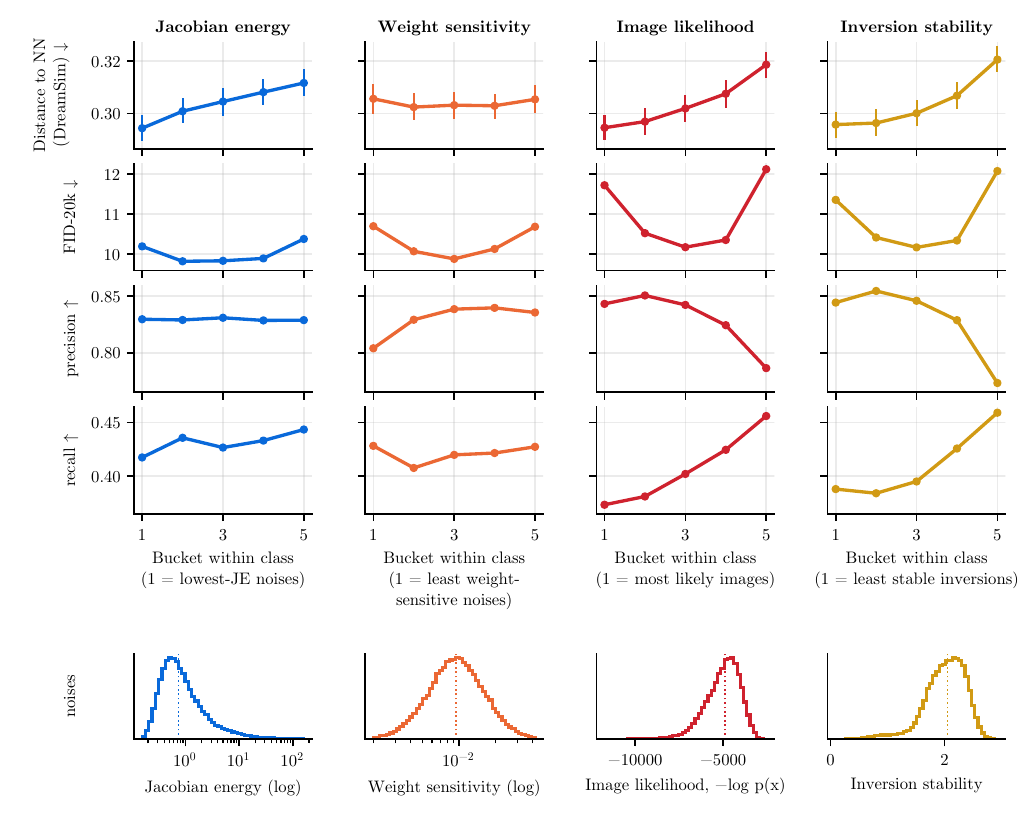}
    \caption{Every measure of \cref{fig:noise-heuristics-comparison}(b) by bucket, for SiT-B/2 (20 Euler steps, CFG 2) on the same 100{,}000 ImageNet-256 noises. Each column is one measure, with five buckets formed within class. Bucket 1 holds the lowest-JE noises, the least weight-sensitive noises, the most likely images and the least stable inversions. Rows give distance to NN with 95\% class-bootstrap intervals, then FID, precision and recall on the 20{,}000 images of each bucket (point estimates, no intervals), and the histogram of scores with its median dotted. Image likelihood is $-\log p(x)$ of the guided flow, and inversion stability is how closely generating an image and inverting it returns the starting noise.}
    \label{fig:noise-heuristics-buckets}
\end{figure*}

\begin{figure*}[!tp]
    \centering
    \IfFileExists{figures/score_picks_cfg2_onepage_3x2_type.pdf}{%
        \noindent\rlap{\ifdefined\pdfliteral\pdfliteral direct {/Span << /ActualText <> >> BDC}\else\fi\includegraphics[width=\textwidth]{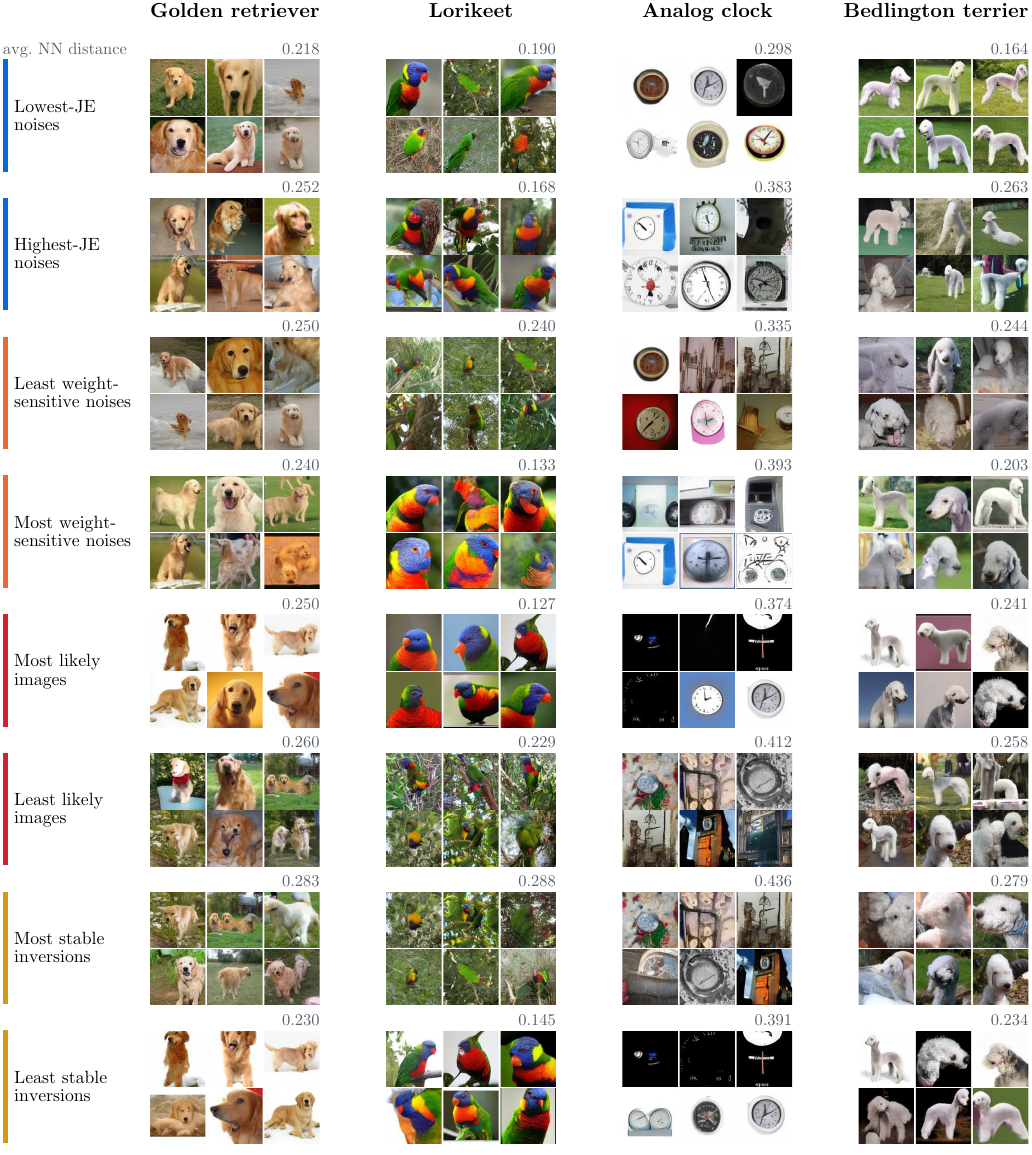}\ifdefined\pdfliteral\pdfliteral direct {EMC}\else\fi}%
        \includegraphics[width=\textwidth]{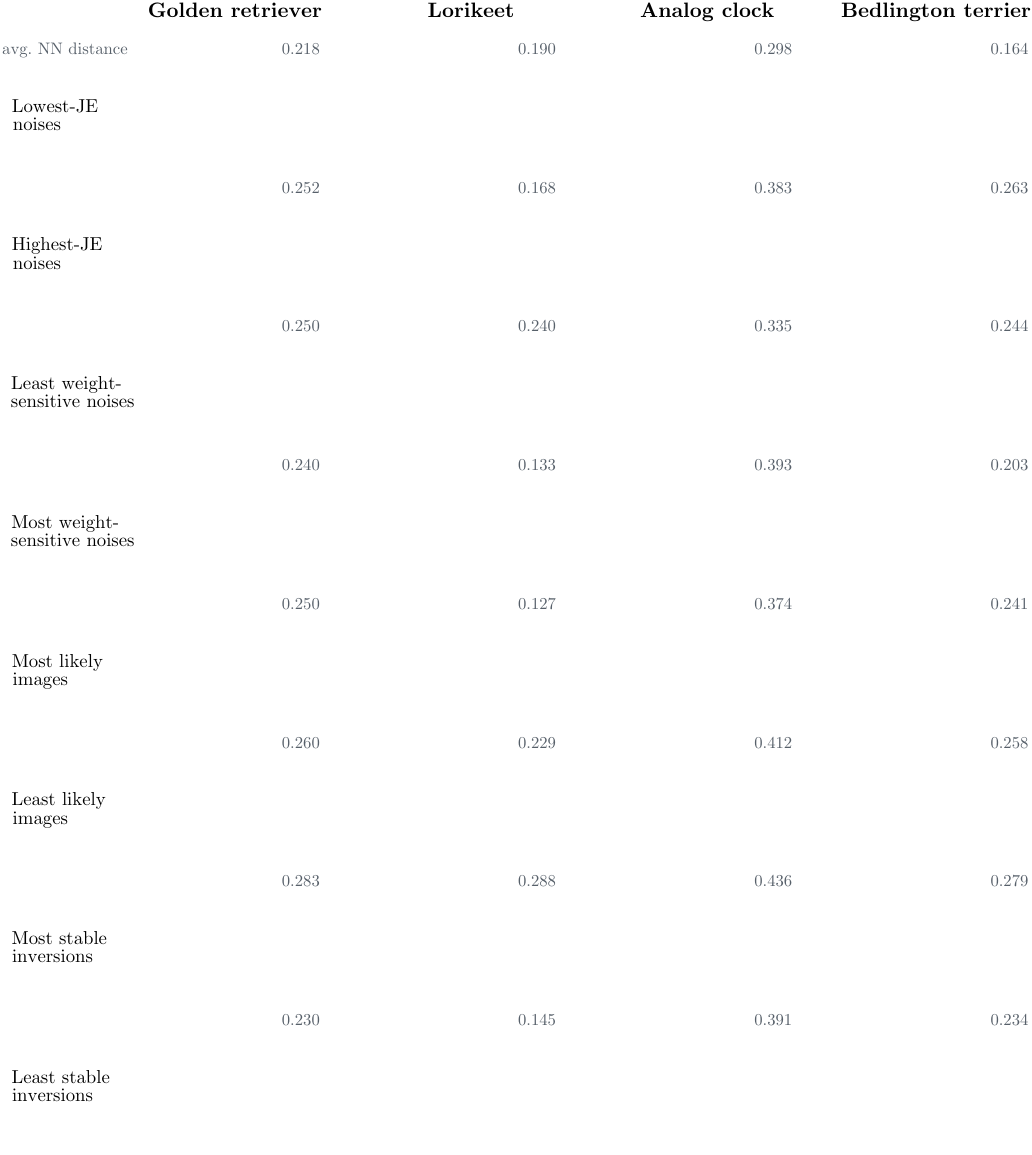}%
    }{%
        \includegraphics[width=\textwidth]{figures/score-picks/variants/score_picks_cfg2_onepage_3x2.pdf}%
    }
    \caption{\textbf{Guided sample images, four classes.} SiT-B/2 with guidance (CFG 2, 20 Euler steps), the setting of \cref{fig:noise-heuristics-comparison}(b). Each column is one class with 1{,}000 noises. For each measure we take the 16 noises it ranks lowest and the 16 it ranks highest within the class, and show six of each. The number above each group is the mean, over all 16 of its images, of each image's DreamSim distance to its nearest ImageNet training image. The classes were fixed in advance, not chosen by the result; \cref{fig:noise-heuristics-comparison}(b) averages over all 1{,}000 classes.}
    \label{fig:score-picks}
\end{figure*}

\paragraph{How well each measure separates typical from atypical images.} On SiT-B/2 (CFG 2, 20 Euler steps, 100{,}000 noises, as in \cref{fig:noise-heuristics-comparison}(b) and \cref{fig:noise-heuristics-buckets}), likelihood separates typical from atypical images at least as well as JE. The 20\% least likely images lie $0.024$ farther from their nearest training image than the 20\% most likely, against $0.017$ for the highest-JE against the lowest-JE noises; inversion stability separates them by a similar $0.025$, with the most stable inversions the least typical, and weight sensitivity no longer separates them. \Cref{fig:score-picks} shows the images each of the four measures picks in four classes, and inversion stability's least stable picks resemble likelihood's most likely ones. \Cref{sec:app-lik-vs-je-images} then compares likelihood and JE alone, which reach similar separation by picking different images.

\subsection{Likelihood and JE pick different images}\label{sec:app-lik-vs-je-images}
Likelihood and JE each place their best 20\% of a class closer to the training images than their worst 20\% in most of the 1{,}000 SiT-B/2 classes (72\% and 78\%), and neither wins consistently. Yet they pick different noises. Within a class of 1{,}000 noises, the rank correlation between JE and $-\log p(x)$ stays near zero ($0.13$ for golden retriever, $-0.12$ for lorikeet), and of the 16 noises each measure ranks best, the two share at most one.

\begin{figure*}[p]
    \centering
    \captionsetup{skip=3pt}
    \includegraphics[width=\textwidth]{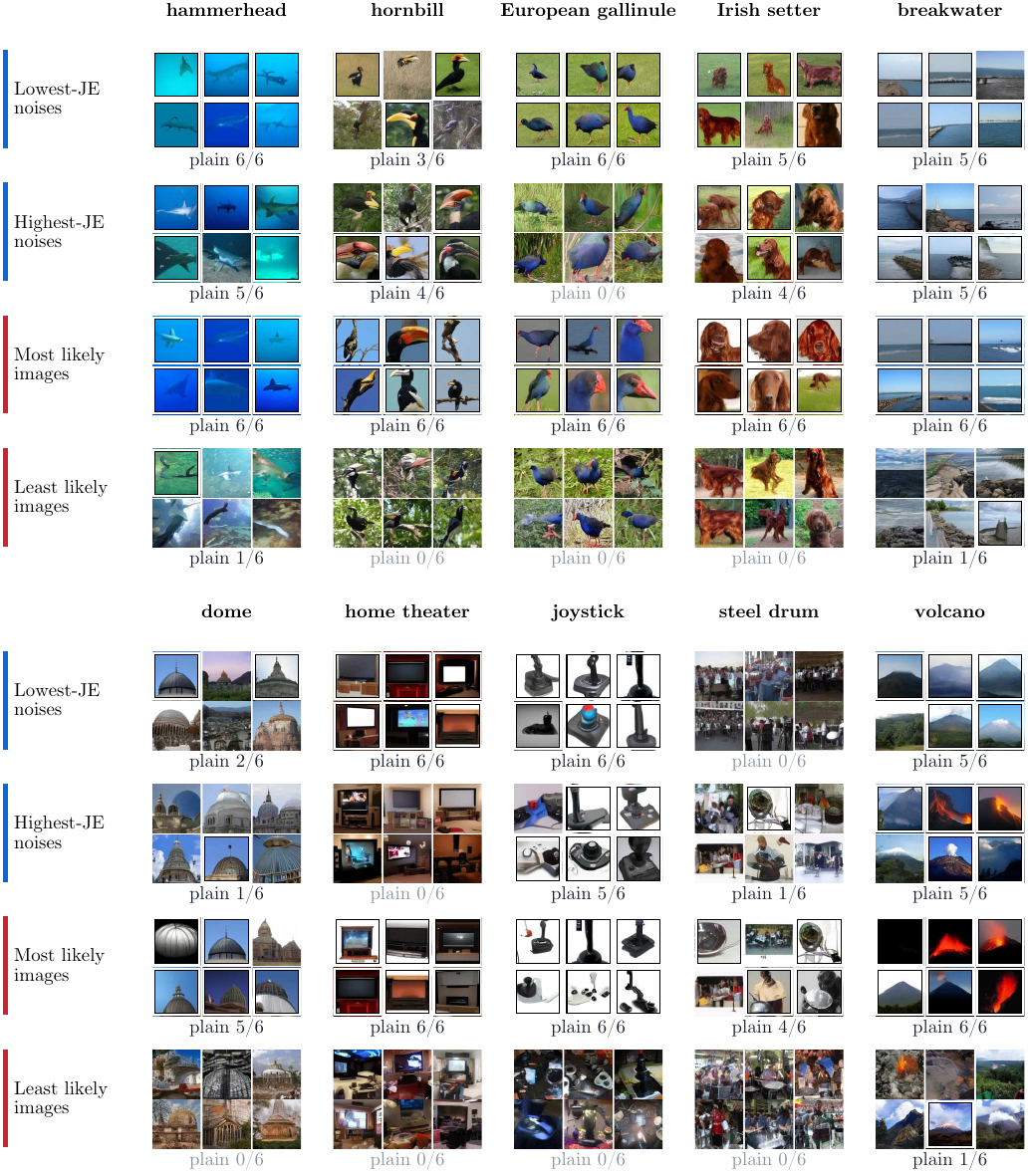}
    \caption{\textbf{SiT-B/2, 20 sampling steps with guidance: across 10 random classes, likelihood picks plain backgrounds; JE far less so.} SiT-B/2 (CFG 2, 20 Euler steps), the setting of \cref{fig:noise-heuristics-comparison}(b), on 10 ImageNet classes drawn at random with a fixed seed, 1{,}000 noises each. Each cell shows 6 of the class's 1{,}000 noises, the 6 most extreme by one measure. Outlined images are those we judged to have a plain background, by eye and blind to measure and class, with even lawns counted as plain; the outlines are our judgment, and readers can judge for themselves. Over all 10 classes, plain backgrounds appear in 57 of the 60 most likely images against 3 of the 60 least likely, and in 44 of 60 lowest-JE against 30 of 60 highest-JE images.}
    \label{fig:plain-grid}
\end{figure*}

\begin{figure*}[p]
    \centering
    \captionsetup{skip=3pt}
    \includegraphics[width=\textwidth]{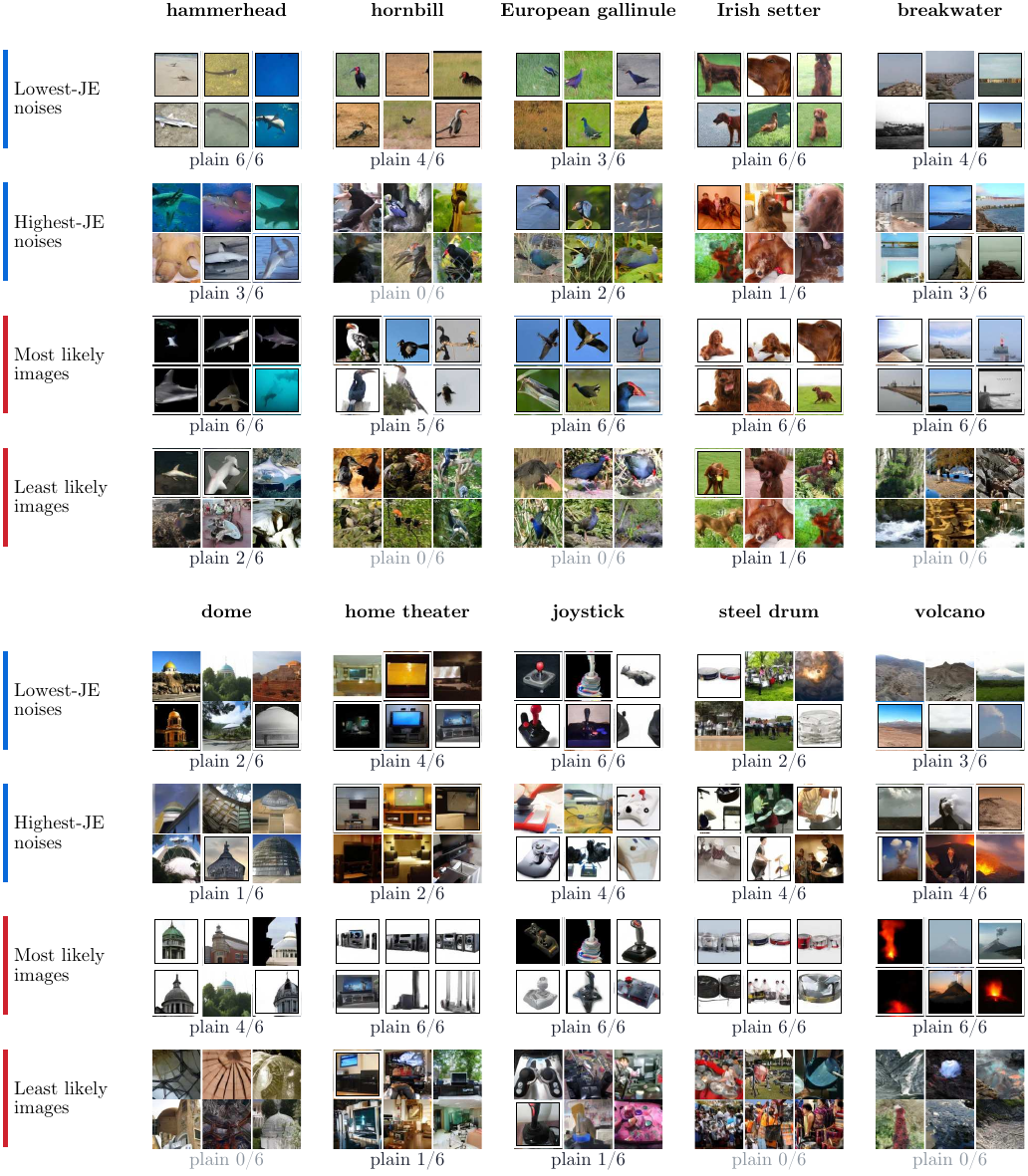}
    \caption{\textbf{iMF-XL/2, one sampling step: likelihood also picks plain backgrounds; JE far less so.} Released iMF-XL/2, one step, no guidance. Same 10 classes, 1{,}000 noises each, measures and picking rule as \cref{fig:plain-grid}; only the model differs. Each cell shows 6 of the class's 1{,}000 noises, the 6 most extreme by one measure. Outlined images are those we judged to have a plain background, by eye and blind to measure and class, as in \cref{fig:plain-grid}. Over all 10 classes, plain backgrounds appear in 57 of the 60 most likely images against 5 of the 60 least likely, and in 40 of 60 lowest-JE against 24 of 60 highest-JE images. The Lipschitz constant is not shown: on 100 noises per class it picked 3 to 6 of the same 6 images as JE in every class.}
    \label{fig:plain-grid-imfxl}
\end{figure*}

The two measures sort by different properties: likelihood picks plain backgrounds, and JE much less so. \Cref{fig:plain-grid} shows the 6 most extreme of 1{,}000 noises per class by each measure in 10 classes drawn at random, with the images we judged to have a plain background outlined (judged blind; lawns counted as plain). Plain backgrounds appear in 57 of the 60 most likely images against 3 of the 60 least likely; for JE the two ends differ far less (44 against 30). We measure image busyness by compressed file size (the $256\times256$ image using WebP with quality 90); higher is busier. Across 1{,}000 classes, compressed file size decreases with log likelihood (median within-class rank correlation $-0.58$), decreases with inversion instability ($-0.50$), yet shows little association with JE ($-0.01$). The likelihood pattern holds just as strongly on one-step iMF-XL/2 (\cref{fig:plain-grid-imfxl}): plain backgrounds appear in 57 of the 60 most likely images against 5 of the 60 least likely, and JE's two ends again differ far less (40 against 24).

\subsection{Lowest- and highest-energy images across classes}\label{sec:app-extremes}

\begin{figure*}[tp]
    \centering
    \IfFileExists{figures/je_extremes_type.pdf}{%
        \noindent\rlap{\ifdefined\pdfliteral\pdfliteral direct {/Span << /ActualText <> >> BDC}\else\fi\includegraphics[width=\textwidth]{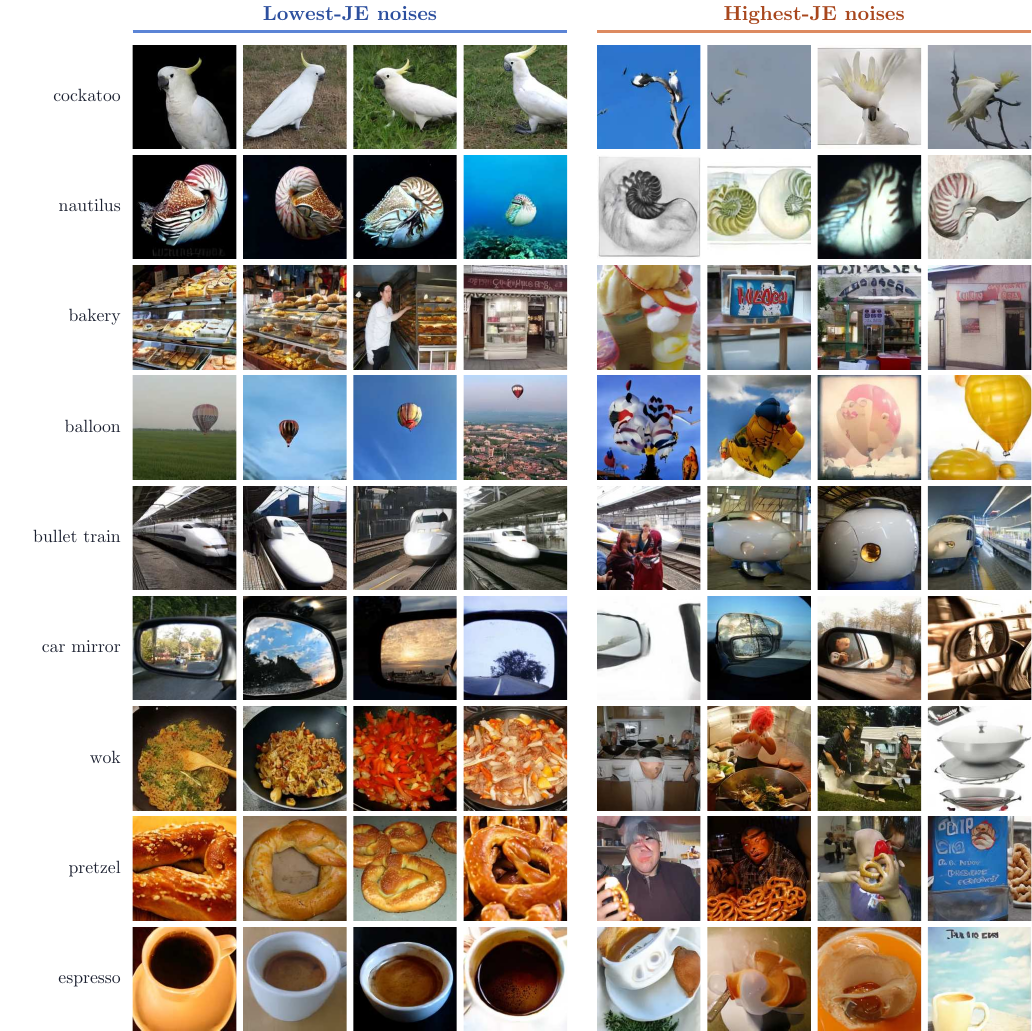}\ifdefined\pdfliteral\pdfliteral direct {EMC}\else\fi}%
        \includegraphics[width=\textwidth]{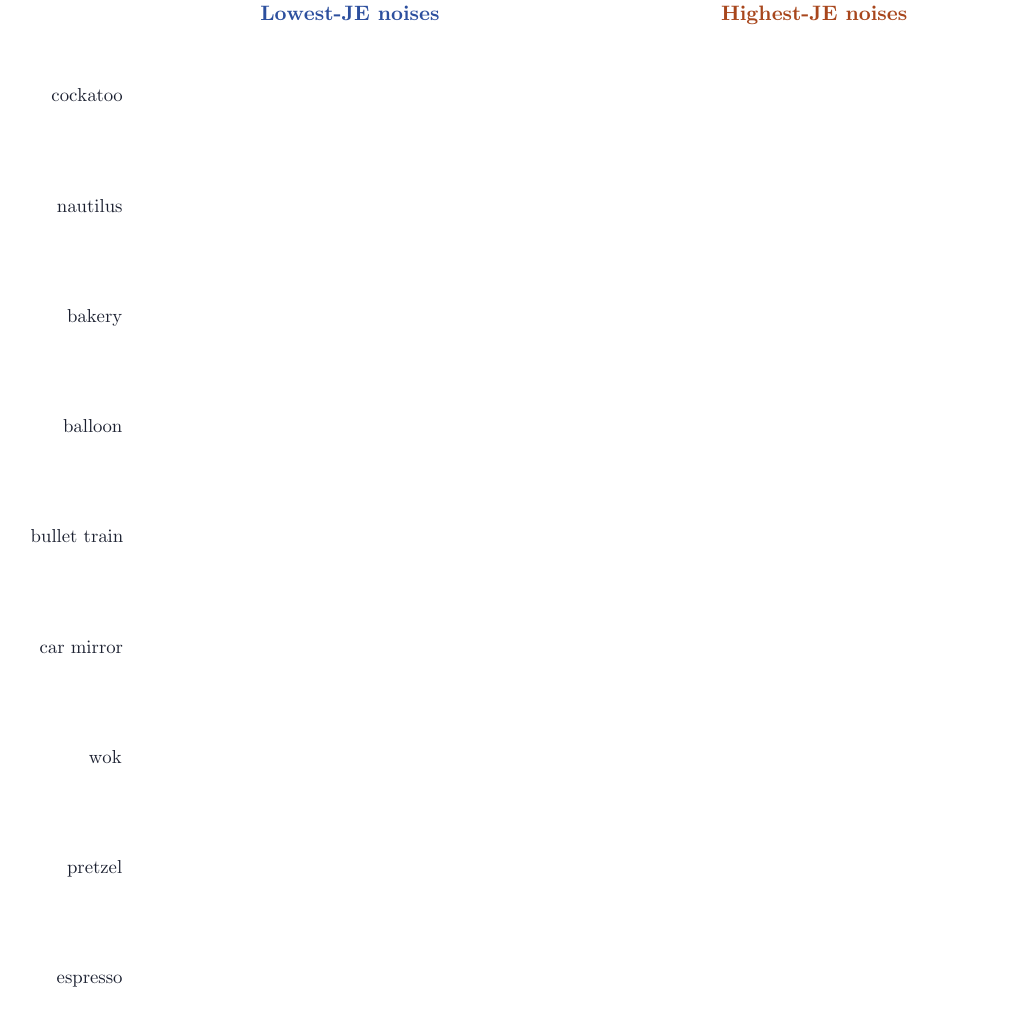}%
    }{%
        \includegraphics[width=\textwidth]{figures/je_extremes.pdf}%
    }
    \caption{iMF-XL/2, one step with CFG $\omega=8$: low Jacobian energy gives typical images; high energy gives the failures. Nine classes. Left: lowest energy. Right: highest energy. Each class has 11{,}112 noises; the four images on each side were chosen by eye from that class's 16 lowest- or 16 highest-energy noises, so the panel shows the two ends rather than their frequency.}
    \label{fig:app-extremes}
\end{figure*}

\Cref{fig:app-extremes} shows, for nine classes, images from the noises with the lowest and the highest one-step Jacobian energy of guided iMF-XL/2. Low-energy noises give clean, canonical views of the class. High-energy noises give the familiar failure modes of one-step generators: merged or duplicated objects, faces that appear on food or cups, and object parts that melt into their surroundings.

\paragraph{Method.} We use the released iMF-XL/2 with its published one-step guidance ($\omega=8$ on $[0.42,0.62]$). For each of the nine classes we draw 11{,}112 Gaussian noises from a fixed per-class seed stream and generate one image per noise. For every noise we estimate the Jacobian energy of the map from noise to the generated latent, $\lVert J(z)\rVert_F^2/d$ with $d=4096$, using eight Rademacher probes as in \cref{sec:measure-stretch}. Within each class we rank the 11{,}112 noises by this energy and keep the 16 with the lowest and the 16 with the highest energy. From each set of 16 we chose four images by eye: typical, recognizable ones from the lowest set, and the clearest failures from the highest set. The figure therefore shows what the two ends look like, not how often each kind of image occurs. Images are shown at their native $256\times256$ resolution, without cropping or editing.

\subsection{Another interpretation: JE$_\Delta$ from the model's learning perspective}\label{sec:app-je-delta}

\begin{figure}[!htbp]
    \centering
    \includegraphics[width=\columnwidth]{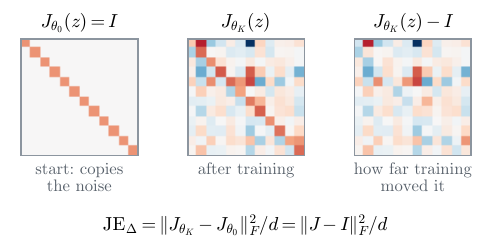}
    \caption{\textbf{JE$_\Delta$ measures how far training moved the map.} Schematic Jacobians of a one-step map $x = z - u_\theta(z)$ at one noise. At the start of training the map copies the noise ($J = I$, left); after training its Jacobian is non-trivial (center). JE$_\Delta$ is the energy of the difference (right).}
    \label{fig:je-delta}
\end{figure}

From the model's learning perspective, JE also measures the stretch training had to add. A one-step generator such as iMF writes its map as $x = z - u_\theta(z)$. We assume that at the start of training $u_\theta \approx 0$, which is typical of residual networks, whose blocks start close to the identity. The map then nearly copies its noise and its Jacobian is close to the identity (\cref{fig:je-delta}, left), so JE starts near 1 for every noise even though training has not yet stretched anything. Training then changes the Jacobian (center), and the change itself, $J - I$, is how far training moved the map (right). Its energy,
\[
  \mathrm{JE}_\Delta(z) = \frac{\lVert J_{\theta_K}(z) - J_{\theta_0}(z)\rVert_F^2}{d} = \frac{\lVert J(z) - I\rVert_F^2}{d},
\]
counts only the stretch the network had to learn. Because $\lVert J - I\rVert_F^2 = \lVert J\rVert_F^2 - 2\,\mathrm{tr}(J) + d$, JE$_\Delta$ equals JE up to the trace term. On iMF-XL/2 that term is small next to JE (median $\mathrm{tr}(J)/d = 0.58$, against JE of about 10), so the two rank noises almost identically (Spearman 0.9996 over 100{,}000 noises). The two routes therefore converge: the stretch a network had to learn from its identity start and the stretch of the map it ends with order noises the same way, and in the comparisons above they also select equally typical noises (\cref{fig:imfxl-score-buckets}).

\subsection{Noise search}\label{sec:app-noise-search}
Each search moves the noise with preconditioned Crank--Nicolson proposals, $z' = \sqrt{1-\beta^2}\,z + \beta\,\varepsilon$, which keep $z$ Gaussian. At each step we draw 8 proposals and keep the one with the lowest or highest 8-probe Jacobian energy, with $\beta = 0.025$ for 1{,}000 steps. This step size is chosen so that the search remains local and images are still recognizable compared to the original image. The pairs in \cref{fig:headline} were chosen by eye from 250 such searches.

\subsection{Drifting models: the discrete codes carry the stretch}\label{sec:app-drift-codes}

Drifting models~\cite{deng2026drifting} differ from the other generators in one special way. They turn two random inputs into an image, a Gaussian noise and 32 discrete codes, each code one of 64 learned vectors added to the conditioning. Which input decides the image, and where does the stretch live?

\paragraph{Jacobian energy with input covariance.}
At a fixed input $w$, let $\delta$ be a zero-mean nudge with covariance $\Sigma_{\mathrm{in}}$. To first order, the output moves by $J(w)\delta$. The expected squared movement per output coordinate is
\begin{equation}
\begin{aligned}
 \mathrm{JE}_{\Sigma}(w)
 &=\frac{\mathbb E\lVert J(w)\delta\rVert_2^2}{d_{\mathrm{out}}}\\
 &=\frac{\operatorname{tr}(J(w)\Sigma_{\mathrm{in}}J(w)^\top)}
         {d_{\mathrm{out}}}
  =\frac{\lVert J(w)\Sigma_{\mathrm{in}}^{1/2}\rVert_F^2}
         {d_{\mathrm{out}}}.
\end{aligned}
\label{eq:je-input-covariance}
\end{equation}
For standard Gaussian noise, $\Sigma_{\mathrm{in}}=I$ and this is \cref{eq:je}. This identity uses the covariance of the nudge and holds for any zero-mean probe with that covariance.

For Drifting, $w=(z,s)$ consists of standard Gaussian noise $z$ and the sum $s$ of 32 independently sampled code embeddings. The two inputs are independent, so their covariance blocks give two additive terms:
\begin{equation}
 \mathrm{JE}_{\Sigma}(z,s)
 = \frac{\lVert J_z\rVert_F^2+
     \lVert J_s\Sigma_s^{1/2}\rVert_F^2}{d_{\mathrm{out}}},
\end{equation}
where $\Sigma_s$ is the sum of the 32 codebook covariances under their sampling distributions. For released Drifting-B and Drifting-L at CFG $1.0$, we use eight Rademacher probes for each term, multiplying the code probes by $\Sigma_s^{1/2}$. The sum of 32 independent code embeddings motivates using its global covariance to set the directions and scales of local nudges. The code term measures derivatives in the continuous embedding space. We check its relation to finite code swaps below.

\begin{figure}[htbp]
    \centering
    \includegraphics[width=\columnwidth]{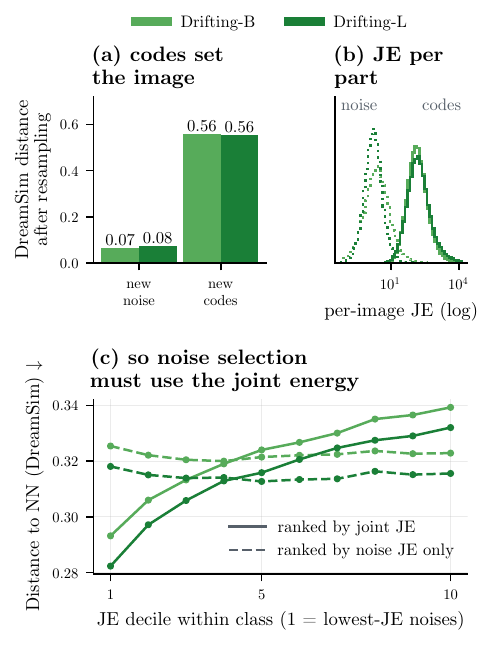}
    \caption{\textbf{Drifting-B and Drifting-L: the discrete codes, not the noise, carry the stretch.} (a) DreamSim distance between two images of the same class after resampling only the noise or only the codes (100 classes, 10 noises $\times$ 10 code sets). (b) Per-image Jacobian energy of the noise part (dotted) and the code part (solid), 100{,}000 pairs per model. (c) Distance to the nearest ImageNet training image per within-class decile, ranked by the joint energy (solid) or by the noise part alone (dashed).}
    \label{fig:drift-codes}
\end{figure}

\paragraph{The codes decide the image.} We cross 10 noises with 10 code sets per class. Changing the codes changes the image; changing the noise barely does: the codes explain 82\% (B) and 81\% (L) of the within-class variation in CLIPScore, the noise 2\% (\cref{fig:drift-codes}a). CLIPScore~\cite{hessel2021clipscore} measures how well an image matches its class: $2.5\max(\cos, 0)$ between the CLIP ViT-B/32~\cite{radford2021clip} embeddings of the image and of the prompt ``a photo of a \{class name\}''. The codes also carry most of the Jacobian energy (\cref{fig:drift-codes}b).

\paragraph{Code energy ranks, it does not measure size.} The codes are discrete, so a derivative with respect to them describes a small move that can never be made. Actually swapping one code changes the image far less than the derivative predicts ($0.028\times$ for B, $0.016\times$ for L), but it orders noises nearly the same way (Spearman $0.70$ and $0.66$). We therefore use code energy only to rank.

\paragraph{Ranked by the joint energy, Drifting behaves like the other generators.} Its deciles follow the same pattern as the other models, and FID is U-shaped (Drifting-B: $6.14$ in the lowest decile, best $4.32$, $5.89$ in the highest; \cref{fig:drift-codes}c). Ranked by the noise part alone, the deciles barely differ, since the noise hardly changes the image.

\subsection{Two-dimensional flows on the tree-shaped distribution}\label{sec:app-toy}
For \cref{fig:noise-heuristics-comparison}(a), we use the tree-shaped distribution from~\cite{karras2024autoguidance} (class A). We train five flow-matching networks on it that differ only in their random seed (seeds 0 to 4); the first is the map shown, and the other four serve weight sensitivity, the spread of a noise's sample across the five networks.
Samples come from the EDM time grid with Heun's method at 35 network evaluations. The noise plane is a $401\times401$ grid on $[-3.5,3.5]^2$, and the samples in the bottom row are $100{,}000$ fixed noises (seed 20261008). For each noise we compute four scores: JE of the noise-to-sample map; weight sensitivity, as above; image likelihood, the exact density of the network's flow at the sample; and inversion instability. Following the round-trip criterion of \citet{qi2024noises}, we score the starting noise $z$ and the recovered noise $z'$ by $1-\cos(z,z')$. For both the tree and SiT-B/2, we use 20 Euler steps in each direction, and on SiT-B/2 the same CFG-2 velocity field throughout (\cref{app:noise-heuristics-buckets}). This measures the error of the numerical round trip. Black lines in the top row mark noises whose samples land in different branch groups of depth at most two.

\section{Generator capacity and inference}
\label{sec:app-generators}

The main text claims that better generators stretch more: training longer, larger models and inference tricks all raise Jacobian energy while bringing images closer to the training data (\cref{fig:size-guidance}). This section first gives the measurements behind that figure (\cref{sec:app-fig6}), then looks at the inference tricks one at a time: guidance, through the Jacobian of a single denoising step (\cref{sec:app-cfg-tweedie}); more sampling steps, which help high-stretch noises most (\cref{sec:app-steps}); and BigGAN's truncation, which separates into noise selection and a sharper model (\cref{sec:app-biggan-trunc}).

\subsection{Model size, training duration, and inference settings}\label{sec:app-fig6}
\Cref{fig:size-guidance} places each generator by two numbers measured on the same images: its median Jacobian energy (horizontal) and the mean DreamSim distance from each image to its nearest ImageNet training image (vertical; lower means closer to the training data). Dot area grows with parameter count.

The top panel of \cref{fig:size-guidance} follows training. Each trail is one of our own runs, measured at successive checkpoints and drawn darker as training goes on: iMF-B/2 from epoch 40 to 160, and GAT-S/2 and GAT-B/2 from epoch 4 to 20, the training length of the GAT paper~\cite{hyun2025gat}.

The bottom panel of \cref{fig:size-guidance} keeps the weights fixed and changes only how samples are drawn. Each trick starts at its model's base point, and the number beside each dot is its setting:

\begin{center}
\small
\setlength{\tabcolsep}{4pt}
\begin{tabular}{@{}l>{\raggedright\arraybackslash}p{0.40\columnwidth}>{\raggedright\arraybackslash}p{0.30\columnwidth}@{}}
\toprule
Trick & Model & Settings \\
\midrule
Guidance & iMF & $\omega = 8$ \\
Guidance$^{\dagger}$ & SiT-XL/2, released, 20 Euler steps & scale 1, 1.5, 2, 3, 4 \\
Truncation & GAT-XL/2 & $\psi = 0.3$ \\
Corrections & SiT-XL/2, 100 steps & $K = 0$ to 4 iterations \\
Steps & SiT-S/2, SiT-B/2 & 5 to 50 steps \\
\bottomrule
\end{tabular}
\end{center}
{\footnotesize $^{\dagger}$A separate set of measurements that does not start from a base point. Corrections use 10{,}000 paired noises per point.}
Jacobian energy is measured where each model draws its randomness: on the latent noise, on the style code for GAT, and on the joint noise and codes for Drifting (\cref{sec:app-drift-codes}). Each trail uses its own 10{,}000 noises, 10 per class, the same noises at every point of the trail, so points along a trail differ only in the model or its setting. The released SiT-XL/2 guidance sweep uses a different checkpoint and noise set from the correction trail.

\subsection{Guidance and the Jacobian of one denoising step}\label{sec:app-cfg-tweedie}
Let $x=x_1+\sigma\varepsilon$ and let $D(x)=\mathbb{E}[x_1\mid x]$ be the ideal denoiser. Tweedie's formula gives $\partial D/\partial x=\mathrm{Cov}[x_1\mid x]/\sigma^2$, both for the class-conditional denoiser $D_c$ and for the unconditional one $D_u$. Flow and velocity parameterizations are affine in $D$, so the same holds for them up to a fixed shift. The law of total covariance over the class posterior $p(c'\mid x)$ splits the unconditional covariance,
\[
\mathrm{Cov}[x_1\mid x]=\underbrace{\mathbb{E}_{c'\mid x}\,\mathrm{Cov}[x_1\mid x,c']}_{W}+\underbrace{\mathrm{Cov}_{c'\mid x}\,\mathbb{E}[x_1\mid x,c']}_{B}.
\]
Guidance is $D_\omega=D_c+w\,(D_c-D_u)$ with $w=\omega-1$. With $C_c=\mathrm{Cov}[x_1\mid x,c]$ its Jacobian is
\[
\sigma^2 J_\omega=C_c+w\,(C_c-W)-w\,B .
\]
The matrix $B$ is positive semidefinite and spanned by the differences between the class means, so along those directions guidance always lowers the stretch and can turn it into a contraction. The term $w\,(C_c-W)$ raises the stretch where class $c$ still has more unresolved variation than the average class under the posterior. When $p(c\mid x)\approx 1$, $W\approx C_c$ and $B\approx 0$, and guidance changes nothing.

The argument needs three assumptions. The denoisers are ideal, so their Jacobians are symmetric posterior covariances. The unconditional branch is the posterior mixture of the conditional ones, $D_u=\sum_{c'}p(c'\mid x)\,D_{c'}$, which training with dropped labels only approximates. Steps are small, so one step's Jacobian is close to $I+h\,\partial v/\partial x$.

For the full sampling map $J=A_K\cdots A_1$, the change in volume adds exactly over steps, $\log\lvert\det J\rvert=\sum_k\log\lvert\det A_k\rvert$, but the change in JE does not. To first order in the guidance change $\delta A_k$,
\[
\delta\lVert J\rVert_F^2=2\sum_k\operatorname{tr}\!\big(J^\top A_K\cdots A_{k+1}\,\delta A_k\,A_{k-1}\cdots A_1\big),
\]
so a step's flattening or stretching counts only through the directions that the other steps amplify. In a two-dimensional example, the one-step identity holds at every step, yet total JE rises for only about half of the noises. On the trained models it rises for most noises (\cref{fig:size-guidance}).

\subsection{More sampling steps help high-stretch noises most}\label{sec:app-steps}

\begin{figure*}
    \centering
    \includegraphics[width=\textwidth]{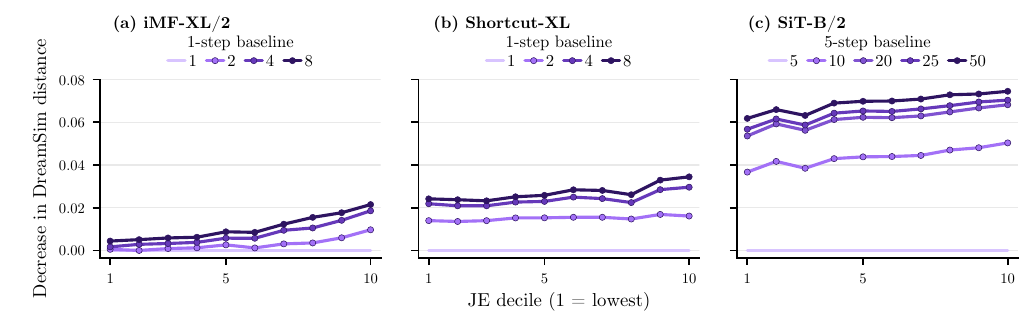}
    \caption{\textbf{Higher-JE noises gain more from additional sampling steps.}
    Each curve shows the drop in mean DreamSim distance to the nearest ImageNet training image compared with the fewest-step run on the same 10{,}000 noises per model.
    We fix the within-class JE deciles at one step for guided iMF-XL/2 and Shortcut-XL, and five steps for unguided SiT-B/2.
    The lightest line marks the zero baseline. Darker curves use more steps.
    For iMF, one and two steps use their published guidance settings. Four and eight steps reuse the two-step guidance with uniform times.}
    \label{fig:app-steps}
\end{figure*}

We compare iMF-XL/2, Shortcut-B, Shortcut-XL, and SiT-B/2. For each model, we generate images from the same 10{,}000 noises at every step count. We rank the noises by JE within each class at the fewest steps evaluated: one step for iMF and Shortcut, and five steps for SiT. We keep those groups fixed and measure how much the mean DreamSim distance to the nearest training image falls as we add steps.

Every JE group improves when we go from one to eight steps in iMF and Shortcut, and from five to fifty steps in SiT-B/2. The highest-JE group sees a larger reduction in mean DreamSim distance than the lowest-JE group in iMF-XL/2, Shortcut-XL, and SiT-B/2, by $0.0171$, $0.0103$, and $0.0127$, respectively (\cref{fig:app-steps}). All three 95\% class-bootstrap intervals exclude zero. Shortcut-B is the exception: its highest- and lowest-JE groups gain similar amounts ($0.0005$ difference, 95\% interval $[-0.0025,0.0034]$). One possibility is that the smaller model still benefits broadly from extra steps, so the overall improvement is much larger than the difference between JE groups.

\paragraph{Overall gains and model capacity.}
From one to eight steps, mean DreamSim distance falls by $0.0122$ in Shortcut-B and $0.0272$ in Shortcut-XL. Over the same step sweep, FID-50k falls by $13.8$ points in Shortcut-B and $7.2$ in Shortcut-XL. The DreamSim gains are similar across JE groups in Shortcut-B and favor high-JE noises in Shortcut-XL. The effect is strongest in iMF-XL/2, even though its average DreamSim gain is only $0.0106$. One possibility is that extra steps help a smaller model across the board. A generator that already performs well at one step may gain more from extra steps on high-JE noises.

\begin{figure*}
\captionsetup{skip=3pt}
    \centering
    \includegraphics[width=\textwidth]{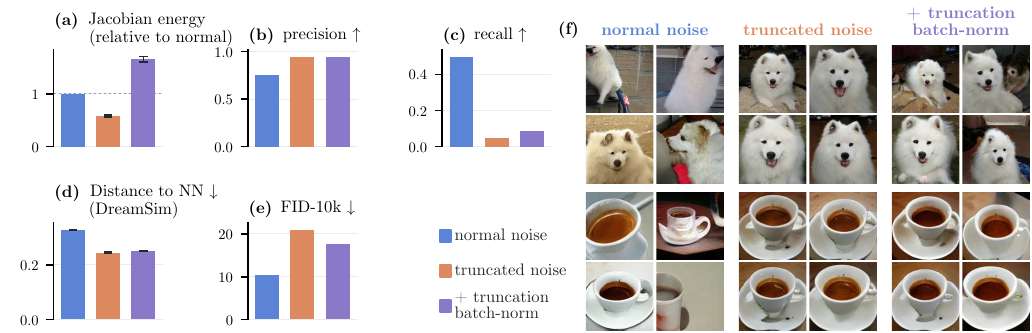}
    \caption{\textbf{BigGAN-deep: truncation is noise selection followed by a sharper model.} Three settings, 10{,}000 paired images each: normal noise; the same identities with truncated noise, $\psi=0.4$, but the default batch-norm (noise selection only); and truncated noise with the truncation batch-norm (effectively changes how stretchy the model is, the official setting). (a) Median pixel Jacobian energy, relative to normal noise. (b) Precision and (c) recall ($k=3$). (d) Mean DreamSim distance to the nearest ImageNet training image. (e) FID-10k. (f) Samoyed and espresso, with the same noises in every column. Whiskers in (a) and (d) are 95\% paired bootstrap intervals; (b), (c) and (e) are point estimates.}
    \label{fig:biggan-trunc-steps}
\end{figure*}

\subsection{BigGAN truncation is noise selection, then a sharper model}\label{sec:app-biggan-trunc}
BigGAN-deep's truncation trick~\cite{brock2019biggan} changes two things at once. It samples the noise from a truncated normal, and it switches the generator's batch-norm statistics to ones recomputed for that noise. \Cref{fig:biggan-trunc-steps} separates the two on the same noises. Truncating the noise alone, a pure noise selection, lowers JE, raises precision and brings images much closer to the training set, but recall collapses. Switching the batch-norm then raises JE and buys back part of the recall, which lowers FID, while precision and the distance to NN barely move. The trick thus combines the two levers of \cref{fig:hypothesis-levers}. The easier noise buys typicality, and the model that stretches more buys back coverage.

\section{Representations and conditioning}
\label{sec:app-tasks}

\Cref{sec:tasks} explores how latent representations and conditioning affect the JE a generation task demands. This section develops path stretch for comparing latent spaces (\cref{sec:app-normalized-path-stretch}), analyzes the relationship between decoder and generator JE (\cref{sec:app-repa-je}), details WordNet conditioning (\cref{sec:app-wordnet-details}), and extends conditioning to self-supervised feature hierarchies (\cref{sec:app-conditioning-representations}).

\subsection{Measuring stretch of latent distributions}\label{sec:app-normalized-path-stretch}

\Cref{sec:encoder} uses path stretch to compare latent representations before training a generator. Here we specify the measurement, compare it with path-integrated JE, and test how well it predicts ImageNet generation FID.

\begingroup

\setlength{\textfloatsep}{9pt plus 2pt minus 2pt}
\setlength{\dbltextfloatsep}{9pt plus 2pt minus 2pt}
\setlength{\intextsep}{8pt plus 2pt minus 2pt}

\subsubsection{What it measures}
In \cref{fig:lipschitz-paradox}, a small change in the noise can move the generated image from one mode to another. In a latent model, some of this stretch can come from the decoder. To probe it before training the generator, we connect neighboring encoded images by a straight segment. A short segment between codes that decode to different image modes can traverse a long path in feature space. A comparable segment within a mode can give a much shorter path (\cref{fig:app-path-stretch-geometry}).

We measure the arc length of this path under $F=\phi\circ D$ and divide it by the segment length expressed in units of the latent radius. For ImageNet, $D$ is the image decoder from the latent space and $\phi$ is the Inception feature map. The arc length is at least the feature distance between the decoded endpoints. It also counts intermediate changes when those endpoints are close. We use this ratio as a proxy for how sharply image modes are separated among neighboring codes.

\begin{figure}[!htbp]
    \centering
    \captionsetup{skip=3pt}
    \includegraphics[width=\columnwidth]{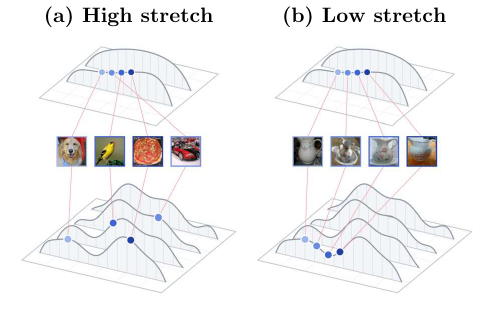}
    \caption{\textbf{Neighbor interpolations reveal high- and low-stretch representations.} Top: successive points on a neighbor interpolation in latent space. Middle: corresponding decoded images. Bottom: their positions in Inception feature space. On the left, small relative latent steps move between semantic classes, giving high path stretch. On the right, they stay within one class and traverse a shorter feature path, giving lower stretch. Colors link corresponding points across the three views. The distributions and image correspondences are schematic.}
    \label{fig:app-path-stretch-geometry}
\end{figure}

Greater stretch can amplify latent errors, demanding greater precision for the same output tolerance. Lower stretch may therefore make a representation easier for smoothness-biased generators to learn (\cref{sec:low-je-bias,sec:models}).

\subsubsection{Formal definition}
\paragraph{Continuous form.}
To compare representations on the same relative scale, let $z_i=E(x_i)\in\mathbb R^d$ be the encoded images, with mean $\bar z$ and radius $r$ given by
\[
 \bar z=\frac{1}{N}\sum_i z_i,\qquad
 r^2=\frac{1}{N}\sum_i\|z_i-\bar z\|^2=dV,
\]
where $V$ is the mean coordinate variance. For paired points $z_i,z_{n(i)}$ with $\delta_i=\|z_{n(i)}-z_i\|>0$, define
\[
 z_t=(1-t)z_i+t z_{n(i)},\qquad
 u_i=\frac{z_{n(i)}-z_i}{\delta_i}.
\]
For a smooth output map $F\colon\mathbb R^d\to\mathbb R^m$ with Jacobian $J_F$, the output arc length, path stretch, and median across pairs are
\begin{equation}
\begin{aligned}
 L_i&=\int_0^1\left\|\frac{d}{dt}F(z_t)\right\|\,dt,\\
 S_i&=\frac{L_i}{\delta_i/r}
      =r\int_0^1\|J_F(z_t)u_i\|\,dt,\\
 \bar S&=\operatorname{median}_i S_i.
\end{aligned}
\label{eq:app-path-stretch}
\end{equation}
For $a>0$, changing coordinates to $\tilde z=az$ and $\tilde F(\tilde z)=F(\tilde z/a)$ leaves $S_i$ unchanged: both $r$ and $\delta_i$ scale by $a$. The normalization removes uniform latent scale, while retaining anisotropic geometry and output units. The median summarizes typical paths.

\paragraph{Discrete form.}
At $t_j=j/M$, $j=0,\ldots,M$, we estimate
\begin{equation}
 \widehat S_i^{(M)}=
 \frac{r}{\delta_i}\sum_{j=1}^{M}\|f_j-f_{j-1}\|,
 \qquad f_j=F(z_{t_j}).
\label{eq:app-path-stretch-discrete}
\end{equation}
For smooth $F$, the polygonal length converges to $L_i$ as the grid is refined.

\paragraph{ImageNet configuration.}
For ImageNet, we use quantized nodes $f_j=\phi_{\mathrm{Inception}}(Q(D(z_{t_j})))$, where $Q$ clips and converts decoded images to 8-bit RGB. The generator's latent normalization is included in $E$, and its inverse in $D$. Every autoencoder uses the same 10,000 ImageNet images; 5,000 queries are paired with their nearest other image in Euclidean latent distance, and $r$ uses the full bank. We report this finite-resolution score with $M=8$ (nine nodes per pair), requiring about 45,000 decoder/feature evaluations per autoencoder, without generator training or backward passes.

\subsubsection{Relation to Jacobian energy}

Unlike the Gaussian noise prior, the latent data distribution has unknown density and generally anisotropic geometry. As in \cref{sec:encoder}, encoded examples provide practical probes of this geometry before generator training. Path stretch adapts the JE perspective in two ways:
\begin{enumerate}
    \setlength{\itemsep}{2pt}
    \setlength{\parskip}{0pt}
    \item \textbf{Probe transitions between samples.} Integrating along a segment captures sensitivity between examples, including sharp changes missed by measurements only at the endpoints. These segments need not follow the data manifold or a generator trajectory.
    \item \textbf{Follow directions selected by the data.} Each path probes the direction toward a neighbor, a local distinction the generator may need to model. JE instead averages squared responses over isotropic directions.
\end{enumerate}

\paragraph{Path-integrated JE bounds directional path stretch.}
For a uniformly random unit direction $v$, the identity-covariance JE in \cref{eq:je} satisfies
\[
 \mathrm{JE}_F(z)=\frac{\|J_F(z)\|_F^2}{m},\qquad
 \mathbb E_v\|J_F(z)v\|^2
 =\frac{m}{d}\mathrm{JE}_F(z).
\]
Using the same latent radius, define the path-integrated JE
\begin{equation}
 A_i=\frac{r^2}{d}\int_0^1\|J_F(z_t)\|_F^2\,dt
     =\frac{mr^2}{d}\int_0^1\mathrm{JE}_F(z_t)\,dt.
\label{eq:app-path-je}
\end{equation}
Cauchy--Schwarz and the Frobenius bound give
\begin{equation}
 S_i^2\le r^2\int_0^1\|J_F(z_t)u_i\|^2\,dt
       \le dA_i.
\label{eq:app-path-direction-bound}
\end{equation}
The square gives greater weight to brief regions of high sensitivity. This quantity also includes directions transverse to the latent segment.

For the directional ablation we instead use an all-direction stretch, taking the root mean square over directions at each location before integrating
\begin{equation}
 S_i^{\mathrm{JE}}=r\int_0^1
 \sqrt{\frac{\|J_F(z_t)\|_F^2}{d}}\,dt.
\label{eq:app-path-root-je}
\end{equation}

\paragraph{Aligned low-rank sensitivity links the two scores.}
If $\sigma_k(t)$ and $v_k(t)$ are the singular values and right singular vectors of $J_F(z_t)$, then
\[
 \|J_F(z_t)u_i\|^2
 =\sum_k\sigma_k(t)^2|\langle v_k(t),u_i\rangle|^2.
\]
When one singular value dominates, both directional and isotropic sensitivity depend mainly on it, provided the neighbor direction has appreciable, stable alignment with its right singular vector. Comparing the path summaries also requires accounting for variation along the path. At a point, a rank-one Jacobian whose right singular vector is orthogonal to $u_i$ has zero directional response.

\paragraph{Following the neighbor direction improves FID prediction.}
On the 20 encoders used below, path stretch has direct Spearman correlations of $0.859$ and $0.842$ with published SiT-B and SiT-XL FID. Averaging over directions gives $0.202$ and $0.233$ on the same encoders. The two measures still agree on which paths stretch more within a given encoder (median within-encoder Spearman $0.744$), so the gap appears when comparing encoders. Natural images have low intrinsic dimension~\cite{pope2021intrinsic}. We suspect that directions transverse to the encoded data probe decoder behavior that training does not constrain well. Neighbor segments emphasize distinctions between real examples, even though a straight segment can leave the data manifold.

\begin{figure*}[!tp]
    \centering
    \captionsetup{skip=3pt}
    \includegraphics[width=\textwidth]{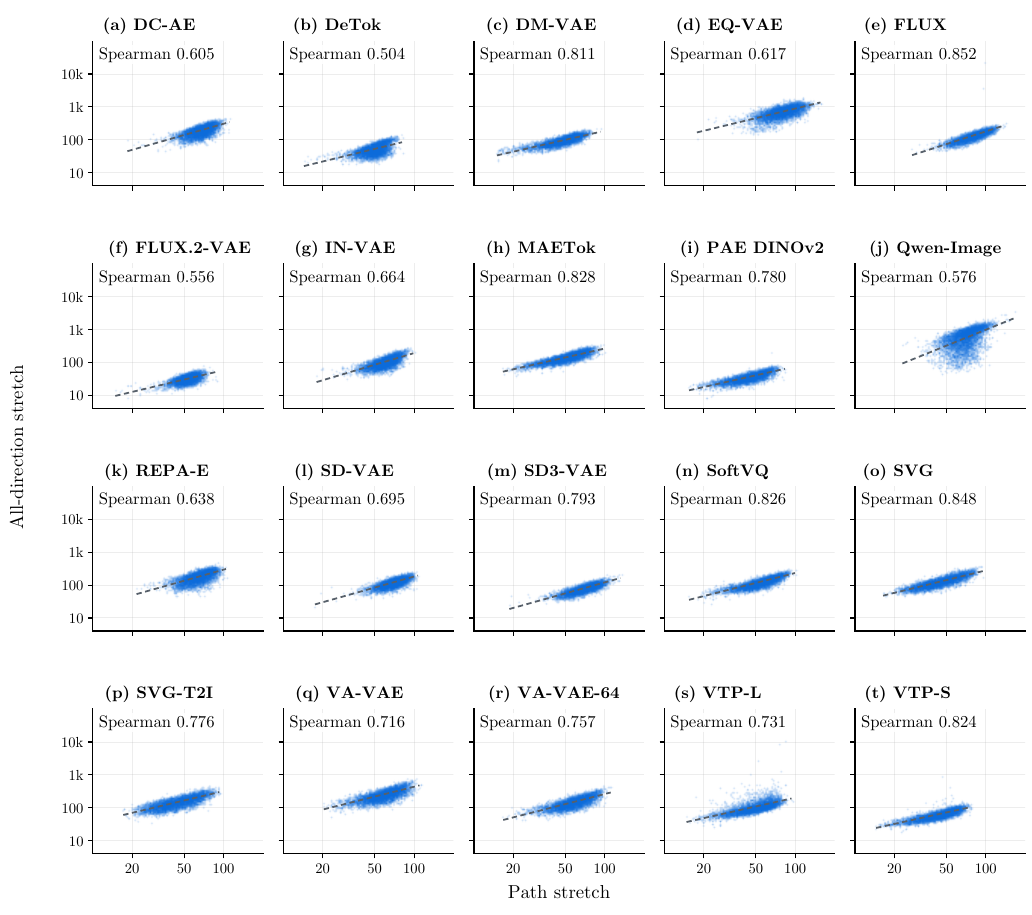}
    \caption{\textbf{Neighbor-path stretch and all-direction stretch along the same segments.} Each panel shows the same 4,999 paths for one encoder. The horizontal axis uses eight intervals between quantized decoder/Inception nodes. For the vertical axis, we estimate the root mean square over directions with eight Rademacher probes at each of nine continuous-pixel nodes, then integrate along the path, as in \cref{eq:app-path-root-je}. Dashed lines are descriptive log--log fits.}
    \label{fig:app-path-stretch-je}
\end{figure*}

\subsubsection{Path stretch predicts ImageNet generation quality}

\paragraph{The cohort is fixed by published coverage.}
We use the same 20 iFID leaderboard encoders for both generator sizes. Each has a published unguided FID for both SiT-B and SiT-XL~\cite{xu2026ifid}. The leaderboard leaves SiT-B blank for RAE, UAE, and the two RAE-T2I variants. These four representations use wide feature vectors. When the input dimension exceeds the transformer width, predicting noise or velocity can be harder than predicting the clean image~\cite{jit}. VTP-B lacks a published unguided SiT-XL result. The matched comparison thus uses coverage on the leaderboard.

\paragraph{The ranking holds across model sizes and FID sources.}
On the same 20 encoders, stretch correlates with reproduced SiT-B and SiT-XL FID at $0.880$ and $0.848$, and with published FID at $0.859$ and $0.842$ (\cref{fig:app-path-stretch-fid-replication}). iFID evaluates the realism of decoded neighbor midpoints~\cite{xu2026ifid}. Path stretch uses the entire connection and its relative latent length. Its direct rank correlations are higher for both published FID targets (\cref{fig:app-path-stretch-ifid-direct}).

\begin{figure}[!htbp]
    \centering
    \captionsetup{skip=3pt}
    \includegraphics[width=\columnwidth]{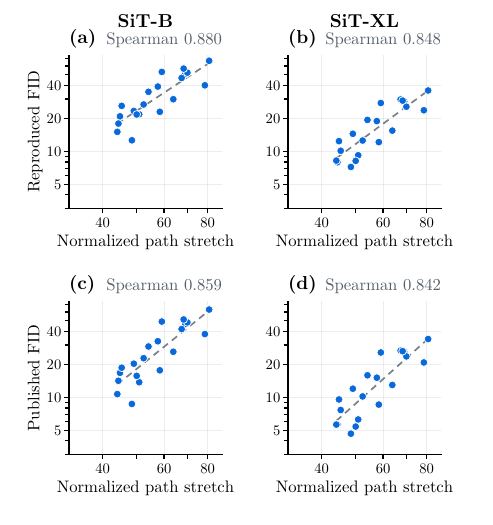}
    \caption{\textbf{Path stretch ranks FID across generator sizes and sources.} Every panel uses the same 20 encoders with published unguided FID for both SiT sizes. Reproduced FID uses 10,000 samples, with 48-step Heun for SiT-B and 250-step SDE sampling for SiT-XL. Published FID uses 50,000 samples. Axes are logarithmic and dashed lines are descriptive log--log fits.}
    \label{fig:app-path-stretch-fid-replication}
\end{figure}

\begin{figure}[!htbp]
    \centering
    \captionsetup{skip=3pt}
    \includegraphics[width=\columnwidth]{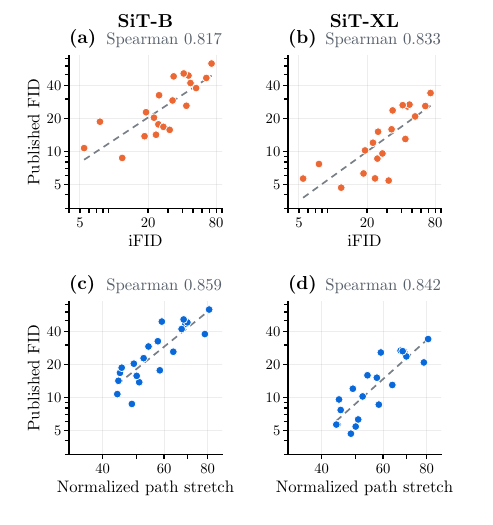}
    \caption{\textbf{Path stretch and iFID compared on the same encoders.} Columns show published unguided SiT-B and SiT-XL FID. Both rows use the same 20 leaderboard encoders and the original published iFID scores. The correlations describe the observed rankings. Dashed lines are descriptive log--log fits.}
    \label{fig:app-path-stretch-ifid-direct}
\end{figure}

\paragraph{The advantage persists when calibration holds out encoders.}
To test calibration robustness, we compare stretch and iFID using leave-one-encoder-out prediction and 100 random three-fold partitions. For each score $T\in\{\bar S,\mathrm{iFID}\}$, we fit
\[
 \log\widehat{\mathrm{FID}}=a+b\log T,\qquad b\ge0.
\]
Standardization and inner leave-one-out ridge tuning use training encoders only, with strengths $\{0.01,0.1,1,10,100\}$. On the leaderboard cohort, stretch gives higher leave-one-out rank correlation and lower prediction error on both generator sizes. Repeated three-fold prediction tests how well the calibration holds when it is fitted on fewer encoders (\cref{fig:app-path-stretch-ifid}).

\paragraph{The original iFID paper subset.}
We also repeat the leave-one-out comparison on the original 13 autoencoders in Xu et al.~\cite{xu2026ifid}. Twelve have a published SiT-B result, since RAE is omitted for that generator size. iFID leads on this smaller subset (\cref{tab:app-path-stretch-cohorts-loo}). Path stretch leads for both sizes in the broader common leaderboard cohort used in the main text.
\begin{table}[!htbp]
    \centering
    \captionsetup{skip=3pt}
    \footnotesize
    \setlength{\tabcolsep}{3.5pt}
    \begin{tabular}{@{}llrrrrr@{}}
        \toprule
        & & & \multicolumn{2}{c}{LOO $\rho$ $\uparrow$} & \multicolumn{2}{c}{log-RMSE $\downarrow$}\\
        Cohort & Model & $n$ & iFID & $\bar{S}$ & iFID & $\bar{S}$\\
        \midrule
        Leaderboard & SiT-B & 20 & .747 & \textbf{.812} & .388 & \textbf{.323}\\
        Leaderboard & SiT-XL & 20 & .761 & \textbf{.792} & .439 & \textbf{.360}\\
        \midrule
        Paper~\cite{xu2026ifid} & SiT-B & 12 & \textbf{.748} & .685 & \textbf{.280} & .414\\
        Paper~\cite{xu2026ifid} & SiT-XL & 13 & \textbf{.852} & .769 & \textbf{.329} & .396\\
        \bottomrule
    \end{tabular}
    \caption{\textbf{Held-out LOO comparison.} Same ridge-calibrated log--log protocol as \cref{fig:app-path-stretch-ifid}, evaluated on the 20 iFID-leaderboard encoders with published unguided FID for both SiT-B and SiT-XL (main text) and on the original 13-VAE subset of~\cite{xu2026ifid}. The same model-size coverage rule is used for both scores.}
    \label{tab:app-path-stretch-cohorts-loo}
\end{table}

\begin{figure}[!t]
    \centering
    \captionsetup{skip=3pt}
    \includegraphics[width=\columnwidth]{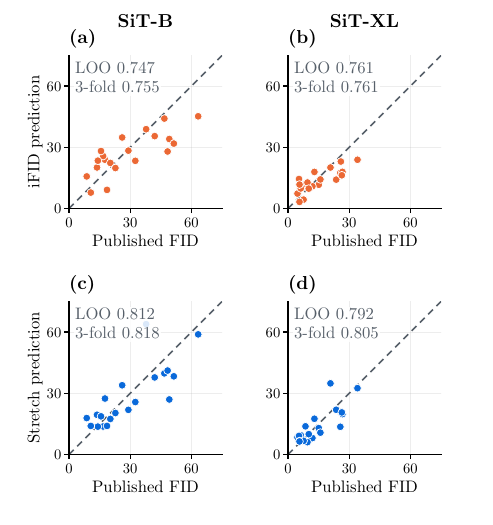}
    \caption{\textbf{Held-out predictions on the 20 matched leaderboard encoders.} Columns show published unguided SiT-B and SiT-XL FID. Rows show separate calibrations for iFID and path stretch. Each point is a leave-one-encoder-out prediction, and the dashed line shows equality. We also report the mean rank correlation over 100 three-fold partitions, pooling the held-out predictions within each partition.}
    \label{fig:app-path-stretch-ifid}
\end{figure}

\subsubsection{Output geometry and conditions for prediction}
We now examine how the output map makes latent spaces comparable, and when the resulting sensitivity predicts generation quality.

\paragraph{Stretch bounds the amplification of latent errors.}
For an actual error pair $(z,\hat z)$ and an output map absolutely continuous along its segment, the output distance is bounded by the output path length:
\[
 \|F(\hat z)-F(z)\|^2
 \le \frac{\|\hat z-z\|^2}{r^2}\,S(z,\hat z)^2.
\]
Here $S(z,\hat z)$ is the continuous-path stretch on that error segment, with the same radius normalization as $S_i$. Our score, computed before generator training, measures stretch between encoded neighbors. Prediction requires these probes to capture sensitivity relevant to generator errors.

\begin{figure*}[t]
\captionsetup{skip=3pt}
    \centering
    \includegraphics[width=\textwidth]{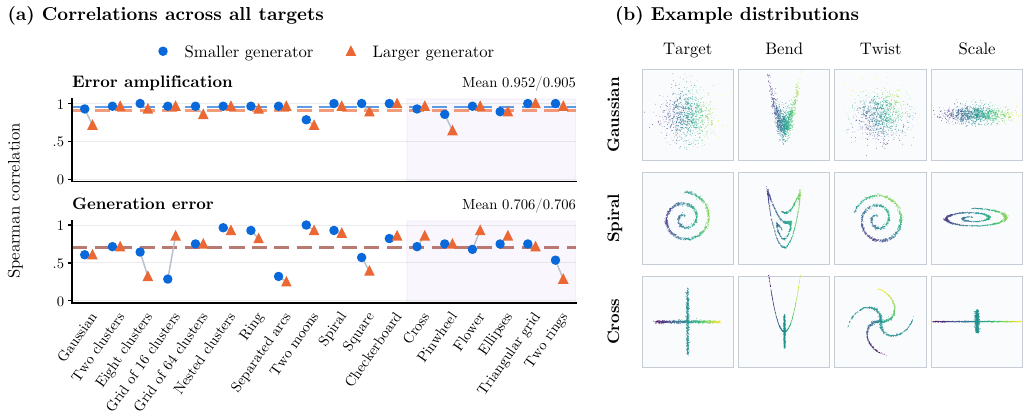}
    \caption{\textbf{Decoder-only stretch tracks amplification more consistently than generation error.} (a) Spearman correlations across seven representations of each of 18 distributions. Amplification is decoded MSE per relative latent MSE; generation error is squared sliced-Wasserstein distance after decoding. Circles and triangles denote smaller and larger generators; numerical pairs follow this order. Dashed lines mark means; shading marks the six held-out distributions. (b) Selected examples from the same seven transformations applied to every distribution. Colors track paired points.}
    \label{fig:app-toy-stretch-summary}
\end{figure*}

\paragraph{Compare latents through the same output error.}
Each decoder brings its latent space into common output coordinates. A fixed feature map then specifies which output changes count as large.

\paragraph{The decoder alone tracks amplification across diverse distributions.}
A feature extractor is optional when Euclidean error in the decoded coordinates is the quantity of interest. We test this case across seven invertible representations of each of 18 two-dimensional distributions (\cref{fig:app-toy-stretch-summary}). Each representation's exact inverse decoder defines $F=D$, bringing all latent spaces into the same target coordinates. We measure RMS stretch along random latent-pair paths before training, then compare it with amplification of the trained models' latent-estimation errors and final decoded generation error under matched training settings.

Averaged over the 18 distributions, the Spearman correlations across representations are $0.952/0.905$ for amplification and $0.706/0.706$ for generation error, for the smaller/larger architectures (\cref{fig:app-toy-stretch-summary}). Stretch tracks amplification more closely than final generation error, which also depends on the size and directions of residual latent errors. The ImageNet comparisons test whether neighbor-path stretch predicts quality in learned representations.

Thus $F=D$ measures error in decoded coordinates, $F=\phi$ suffices when inputs already share output coordinates, and $F=\phi\circ D$ combines both steps. Setting the entire map to $I$ gives $S_i=r$ on every straight path and cannot distinguish equal-radius latent distributions.

\paragraph{Inception stretch transfers beyond Inception evaluation.}
Inception supplies the classification-trained geometry used by FID~\cite{heusel2017fid}. On the same 20 leaderboard encoders, DINOv2 CLS and mean-patch stretch rank FID comparably to Inception for both SiT-B and SiT-XL; DreamSim gives a weaker positive association (\cref{fig:app-path-stretch-features}). Inception stretch also correlates with FD-DINOv2, FD-DreamSim, and FD-MAE CLS more strongly than stretch in each evaluator's own space. MAE patch means, pixels, and random features give negative FID associations. The evaluator rankings are themselves closely related: FID versus FD-DINOv2 has $\rho=0.988/0.989$ for SiT-B/SiT-XL.

\FloatBarrier
\begin{figure*}[t]
\captionsetup{skip=3pt}
    \centering
    \includegraphics[width=\textwidth]{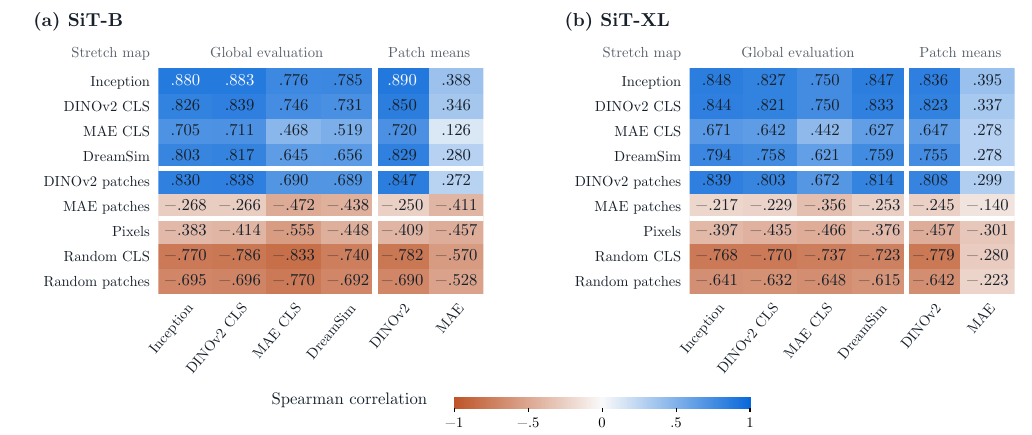}
    \caption{\textbf{Path stretch transfers across learned feature spaces.} Spearman correlations of $\bar S$ (rows) with generation Fr\'echet distances (columns) for the 20 leaderboard encoders. Maps share 4,999 neighbor paths and nine decoded nodes per encoder. MAE uses unmasked ViT-B, DINOv2 uses ViT-B/14 with four registers, and DreamSim uses unit-normalized ensemble embeddings~\cite{fu2023dreamsim}. All distances use 10,000 generated images; FID retains the original ADM reference moments. Sampling is Heun48 for SiT-B and SDE250 for SiT-XL. Random MAE scores combine three weight seeds geometrically.}
    \label{fig:app-path-stretch-features}
\end{figure*}

\paragraph{Fixed generator references recover the FID association.}
We retain the source decoder $D_A$ and replace Inception by a fixed reference encoder $E_B$ followed by SiT-B hidden features $H_B$:
\[
 F_{A,B}^{t,\epsilon}(z)
 =H_B\!\left((1-t)E_B(Q(D_A(z)))+t\epsilon,t\right).
\]
Reference $B$ stays fixed across the 20 candidate encoders. DM-VAE gives strong FID associations; the other references vary widely (\cref{tab:app-path-stretch-generator-features}). Clean trained SiT features do not improve on encoder-only scores for any reference, and random-SiT controls retain strong associations. Trained generator features are therefore not required for the association.

\clubpenalty=10000
\widowpenalty=10000
Across the five reference models and twelve blocks, native clean generator activations align more closely with MAE CLS than Inception features of their reconstructions (mean debiased linear centered kernel alignment $0.407$ versus $0.088$). Inception gives stronger stretch--FID correlations despite its lower activation alignment.

\begin{table}[!htb]
    \centering
    \captionsetup{skip=3pt}
    \footnotesize
    \setlength{\tabcolsep}{3pt}
    \begin{tabular}{@{}lrrrr@{}}
        \toprule
        Reference & \shortstack{Encoder\\only} & \shortstack{Trained\\$t=0$} & \shortstack{Random\\$t=0$} & \shortstack{Trained\\$t=.8$}\\
        \midrule
        SD-VAE & $-.095$ & $-.125$ & $-.263$ & $-.212$\\
        REPA-E & .191 & .045 & .343 & .606\\
        VA-VAE & .752 & .427 & .728 & .803\\
        DM-VAE & .758 & .747 & .851 & .851\\
        FLUX.2-VAE & .277 & .239 & .469 & .505\\
        \midrule
        Inception & \multicolumn{4}{c}{.880}\\
        \bottomrule
    \end{tabular}
    \caption{\textbf{Fixed generator representations provide alternative reference geometries.} Spearman correlations of $\bar S$ with reproduced SiT-B FID for the 20 leaderboard encoders. The five fixed references also belong to this cohort. $Q$ quantizes decoded images; $E_B$ includes reference latent normalization. Null-conditioned SiT-B features concatenate all twelve blocks. The exploratory sweep uses $t\in\{0,.2,.5,.8\}$; scores from two noise draws, fixed along each path and matched across candidates, are combined geometrically. Random controls retain $E_B$, set residual gates to one, and combine three weight seeds geometrically; noisy random controls were not measured.}
    \label{tab:app-path-stretch-generator-features}
\end{table}

\paragraph{Conditions for predicting quality.}
Prediction requires probes that cover the locations, directions, and scales of generator errors. For the 18 two-dimensional distributions, we use RMS stretch over random pairs. For ImageNet, we use the median neighbor-path score $\bar S$. Neither score substitutes for stretch along actual generator errors in the bound. Differences in relative latent errors, their directions, and reconstruction fidelity can offset lower stretch; equal training budgets do not make these factors equal. On the 20-encoder leaderboard cohort, held-out stretch predictions are more accurate than iFID for both SiT-B and SiT-XL (\cref{fig:app-path-stretch-ifid}).

\endgroup

\begingroup

\subsection{Decoder and generator sensitivities \mbox{are inversely related}}\label{sec:app-repa-je}
\makeatletter\@clubpenalty=10000\makeatother
\clubpenalty=10000
\widowpenalty=10000
\displaywidowpenalty=10000

A latent generator does part of the work of mapping noise to an image, and its decoder does the rest. The chain~rule~gives
\[
 J_{D\circ G}(\xi)=J_D(G(\xi))\,J_G(\xi).
\]
How these responses combine depends on which directions each map stretches. The product evaluates $J_D$ at the generated latent $G(\xi)$. Our decoder JE comparison uses encoded real images, and the generated-path measurements below probe the decoder along the generator's outputs. We ask whether decoders with higher JE tend to be paired with generators with lower JE at comparable quality.

\paragraph{Measure each map in its own output space.}
We use the same 20 encoders as \cref{sec:encoder}. For each encoder, we measure SiT-B and SiT-XL generator JE at 10,000 Gaussian inputs using 48-step Heun sampling without guidance. We express both generators' outputs in the latent coordinates used by the SiT-B decoder. We measure decoder JE at 10,000 encoded real images, using pixels or Inception features as outputs. For each input, we average over four Rademacher probes for the generator or eight for the decoder and divide by the output dimension as in \cref{eq:je}. We report the median over inputs.

\paragraph{Adjust for generation quality.}
We adjust each generator measurement for the published unguided FID of the same model size. For each encoder $i$, we rank its decoder score, generator score, and reference FID among the 20 encoders. To adjust for FID, we fit each score's ranks to FID ranks. For either score $q$, with $R$ denoting ranks, we write
\[
 R(q_i)=a_q+b_qR(\mathrm{FID}_i)+e_{q,i}.
\]
The usual Spearman correlation compares the original score ranks. The partial Spearman correlation compares the two sets of residuals $e_{q,i}$, which are the parts left after subtracting their fitted trends with FID. We also repeat each adjustment with the other model size and with reproduced FIDs, keeping the same 20~encoders~throughout.

\paragraph{Higher pixel decoder JE goes with lower generator JE.}
For SiT-B, the raw and FID-adjusted Spearman correlations are $-0.714$ and $-0.741$ in pixels (\cref{fig:app-decoder-generator-pixel-je}) and $-0.716$ and $-0.723$ in Inception features (\cref{fig:app-decoder-generator-inception-je}). For SiT-XL, they are $-0.705$ and $-0.744$ in pixels and $-0.711$ and $-0.725$ in Inception features. The association remains negative across all four FID~references~(\cref{tab:app-decoder-generator-fid-sources}).

\paragraph{The association survives a change of latent units.}
Uniformly rescaling the latent coordinates multiplies generator JE and divides decoder JE by the same squared factor. To check whether latent scale accounts for the association, we multiply decoder JE by the mean latent-coordinate variance $V$ and divide generator JE by $V$. For SiT-B, the raw and adjusted correlations weaken to $-0.550$ and $-0.600$ in pixels and $-0.550$ and $-0.593$ in Inception features. For SiT-XL, they weaken to $-0.558$ and $-0.614$ in pixels and $-0.556$ and $-0.605$ in Inception features.

\begin{table*}[!t]
    \centering
    \small
    \setlength{\tabcolsep}{2.5pt}
\begin{tabular}{@{}lrrrr@{}}
\toprule
 & \multicolumn{2}{c}{SiT-B FID reference} & \multicolumn{2}{c}{SiT-XL FID reference}\\
\cmidrule(lr){2-3}\cmidrule(l){4-5}
Comparison & Reproduced & Published & Reproduced & Published\\
\midrule
Pixel decoder JE vs. SiT-B JE & $-0.714/-0.739$ & $-0.714/-0.741$ & $-0.714/-0.740$ & $-0.714/-0.745$\\
Inception decoder JE vs. SiT-B JE & $-0.716/-0.717$ & $-0.716/-0.723$ & $-0.716/-0.721$ & $-0.716/-0.725$\\
Pixel decoder JE vs. SiT-XL JE & $-0.705/-0.735$ & $-0.705/-0.739$ & $-0.705/-0.737$ & $-0.705/-0.744$\\
Inception decoder JE vs. SiT-XL JE & $-0.711/-0.715$ & $-0.711/-0.722$ & $-0.711/-0.720$ & $-0.711/-0.725$\\
Generated-path decoder stretch vs. SiT-B JE & $-0.487/-0.495$ & $-0.487/-0.578$ & $-0.487/-0.511$ & $-0.487/-0.526$\\
Generated-path decoder stretch vs. generator stretch & $-0.898/-0.781$ & $-0.898/-0.813$ & $-0.898/-0.765$ & $-0.898/-0.773$\\
\bottomrule
\end{tabular}
    \caption{\textbf{Higher decoder sensitivity accompanies lower generator sensitivity.} Each cell gives raw and FID-adjusted Spearman correlations on the same 20 encoders. The raw correlation stays fixed across each row. Reproduced FID uses 10,000 samples with unguided Heun-48 for SiT-B or SDE-250 for SiT-XL. Published FID uses 50,000 samples. Both generated-path comparisons use SiT-B.}
    \label{tab:app-decoder-generator-fid-sources}
\end{table*}

\paragraph{The inverse association holds at generated latents.}
We repeat the decoder measurement at 10,000 latents generated by each SiT-B model, using eight Rademacher probes per latent. We keep generator JE fixed and adjust for published SiT-B FID. The raw and adjusted correlations are $-0.710$ and $-0.739$ in pixels and $-0.714$ and $-0.708$ in Inception features. Each differs by less than $0.015$ from its counterpart at encoded~real~images.

\begin{figure}[!t]
    \centering
    \includegraphics[width=\columnwidth]{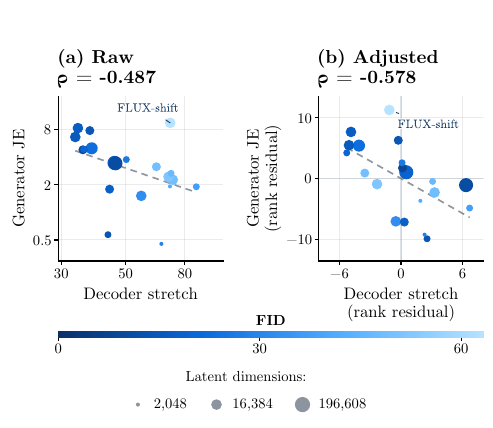}
    \caption{\textbf{Decoder stretch along generated paths is inversely related to generator JE.} Decoder stretch is the median across 64 fixed-class Gaussian arcs sampled at 33 nodes each. The estimate still changes between 17 and 33 nodes, so we treat it as approximate. The generator JE, cohort, colors, and \mbox{FID adjustment follow \cref{fig:app-decoder-generator-pixel-je}}.}
    \label{fig:repa-je-comparison}
\end{figure}

\begin{figure}[!t]
    \centering
    \includegraphics[width=\columnwidth]{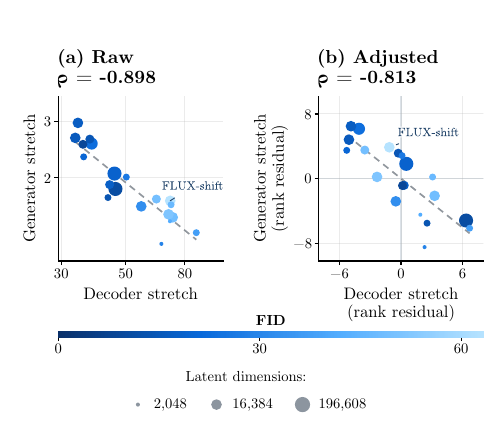}
    \caption{\textbf{The two stages share the stretch along generated paths.} Generator and decoder stretch are each medians over the same 64 arcs. The 33-node estimates and the plot \mbox{conventions follow \cref{fig:repa-je-comparison}}.}
    \label{fig:app-decoder-generator-stretch}
\end{figure}

\paragraph{Stretch along generated paths gives a complementary check.}
We also trace 64 paths used by SiT-B. Each starts from two independent standard Gaussian noises at a fixed class and joins them by a sine--cosine arc. Let $L_\xi$, $L_z$, and $L_f$ be the arc lengths in noise space, in the generated latent space, and in the decoded Inception feature space. The decoder stretch is $S_{D,\mathrm{on}}=L_f/(L_z/r)$, with the real-data latent radius $r=\sqrt{d_z V}$. It follows the decoder along the locations and directions explored by the generator. The median of these path scores is inversely related to generator JE, though the association is weaker than for pixel decoder JE (\cref{fig:repa-je-comparison}). The two generator measures can rank encoders differently. FLUX-shift has generator stretch $1.70$ and $\sqrt{\mathrm{JE}}=3.07$, the largest gap in the cohort. Removing it changes the mixed comparison from $-0.487$ to $-0.667$ in raw rank correlation and from $-0.578$ to $-0.645$ after adjustment for published SiT-B FID. Both remain weaker than the corresponding pixel and Inception \mbox{decoder JE comparisons}.

\begin{figure}[!t]
    \centering
    \includegraphics[width=\columnwidth]{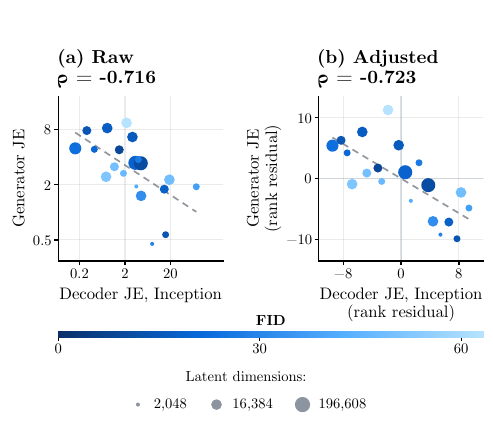}
    \caption{\textbf{The inverse association also holds in Inception features.} The decoder maps a latent to an image and then to Inception features. The inputs, generator measurements, and rank adjustments are the same as in \cref{fig:app-decoder-generator-pixel-je}.}
    \label{fig:app-decoder-generator-inception-je}
\end{figure}

\begin{figure}[!t]
    \centering
    \includegraphics[width=\columnwidth]{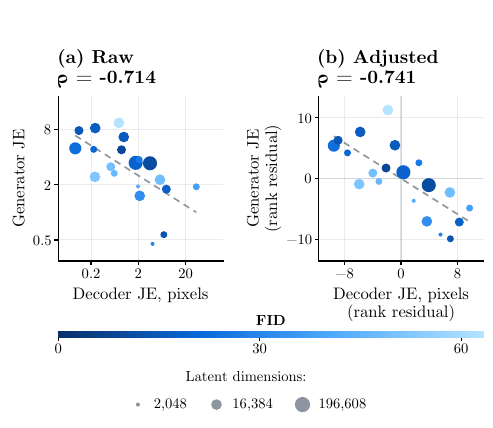}
    \caption{\textbf{Pixel decoder JE is inversely related to generator JE.} Each point is one encoder and its SiT-B generator. Decoder JE uses 10,000 encoded real images with eight Rademacher probes each. Generator JE uses 10,000 Gaussian inputs with four Rademacher probes each. We average over probes, divide by the output dimension, and take the median over inputs. Panel (a) shows raw values on log axes. Panel (b) shows rank residuals after adjustment for published SiT-B FID. Color shows published SiT-B FID and marker area shows latent dimension.}
    \label{fig:app-decoder-generator-pixel-je}
\end{figure}

The same paths define generator stretch $S_G=(L_z/r)/(L_\xi/\sqrt{d_\xi})$, where $d_\xi$ is the noise dimension. Their product equals the full path stretch:
\[
 S_G\, S_{D,\mathrm{on}} = \frac{L_f}{L_\xi/\sqrt{d_\xi}}.
\]
\par\noindent
Generator and decoder stretch are strongly inversely related (\cref{fig:app-decoder-generator-stretch}). This comparison illustrates how the total stretch is distributed between stages. In this calculation, the same latent path length is in the numerator of one score and the denominator of the other. The identity applies to \mbox{each path individually}.

\looseness=-1
These comparisons are consistent with a decoder supplying part of the stretch needed for generation. The FID adjustment accounts for a trend with sample quality. The measured associations are observational, and the path estimates still change under grid refinement.

\endgroup

\setlength{\textfloatsep}{9pt plus 2pt minus 2pt}\setlength{\dbltextfloatsep}{9pt plus 2pt minus 2pt}
\subsection{WordNet details}\label{sec:app-wordnet-details}

\begin{figure*}[t]
\captionsetup{skip=3pt}
    \centering
    \includegraphics[width=\textwidth]{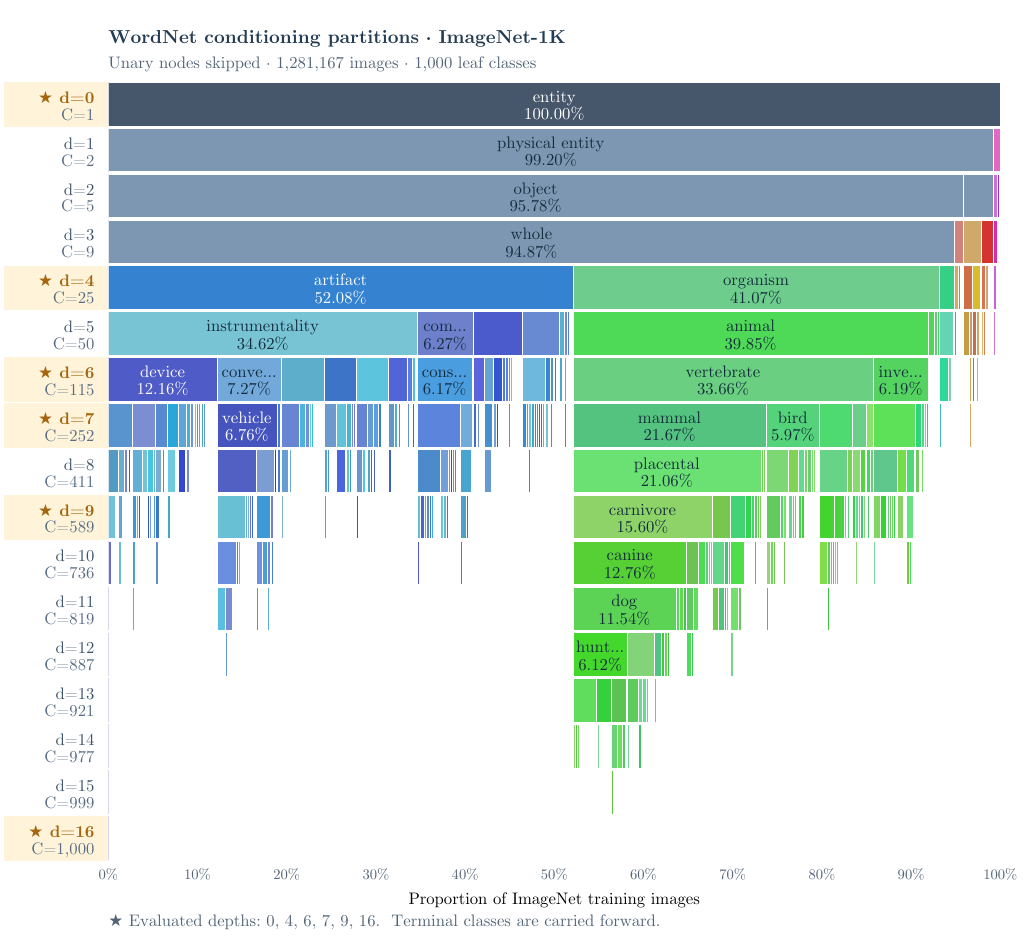}
    \caption{WordNet conditioning partitions of ImageNet-1K after skipping unary nodes. Each row covers all 1,281,167 training images; rectangle width gives the fraction assigned to a condition. Aligned rectangles show nested refinements, and terminal classes remain in later rows. $C$ denotes the number of conditions. Stars mark the six evaluated depths, $d\in\{0,4,6,7,9,16\}$.}
    \label{fig:wordnet-depth-proportions}
\end{figure*}

\begin{figure*}[!t]
\centering
\includegraphics[width=\textwidth]{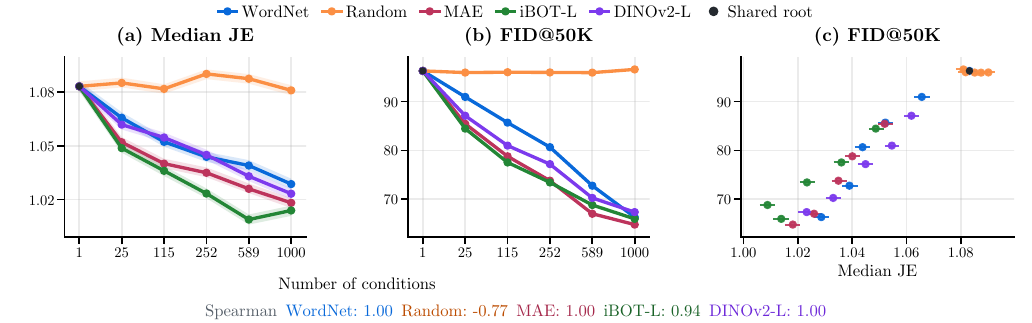}
    \caption{{\textbf{Conditioning with additional frozen representations.} Median endpoint JE (100K noises) and FID (50K samples) for matched SiT-S/2 training budgets. (a,b) Nested partitions with increasing condition counts. (c) FID versus median JE. Bands and horizontal error bars show 95\% noise-bootstrap intervals.}{}}
    \label{fig:app-conditioning-representations}
\end{figure*}

\paragraph{Tree.} We build the hierarchy from the WordNet hypernym graph~\cite{miller1995wordnet}, restricted to the 1{,}000 ImageNet-1K classes and their ancestors, with the root \emph{entity}. A synset with several hypernyms keeps the deepest one (ties broken by the smaller WordNet ID), so that every image belongs to exactly one node at each depth. We skip unary nodes, those with a single child, so that every level splits at least one condition. A node's depth is its number of edges from the root after this step, which gives 17 levels: depth 0 is the root and depth 16 contains every ImageNet class as its own node.

\paragraph{Conditions at each depth.} At depth $d$, each image takes the label of its ancestor at depth $d$, and a class whose leaf lies above depth $d$ keeps its own label, so every depth partitions all 1{,}281{,}167 training images (\cref{fig:wordnet-depth-proportions}). We train at depths 0, 4, 6, 7, 9 and 16, which have 1, 25, 115, 252, 589 and 1{,}000 conditions. We chose these depths so that the normalized entropy of the condition labels is nearly equally spaced between them.

\paragraph{Random control.} The control draws one random permutation of the training images over the leaf classes, keeping each class's size, and applies the same tree at every depth. Each condition then keeps its number of images but no longer groups similar ones.

\paragraph{Path stretch within a condition.}
Path stretch measures how separated the modes of a distribution are. In \cref{sec:encoder} we hold the data fixed and compare latent spaces. Here we hold the space fixed, raw pixels, and change the distribution instead: each conditioning splits ImageNet into subsets, and we ask how much mode separation remains within a condition. We apply \cref{eq:app-path-stretch-discrete} directly to training images, before training any generator, and call the result path stretch on pixels. At each depth we pair 5,000 queries with their nearest reference in pixel space among images that share the query's condition, using two banks of 512 reference images per condition and excluding the query itself. We interpolate the original RGB images at nine points, quantize to 8-bit, and measure arc length in Inception features. We use one global pixel radius and take the geometric mean of the two banks' median path stretches.

\begin{figure}[!htbp]
    \centering
    \captionsetup{skip=3pt}
    \includegraphics[width=\columnwidth]{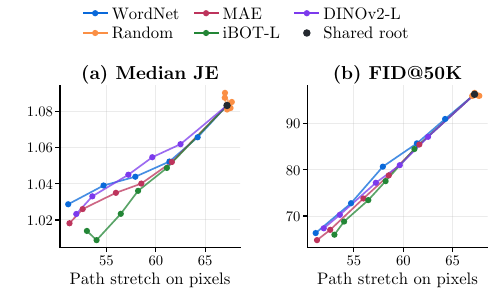}
    \caption{\textbf{Conditionings with lower path stretch on pixels have lower JE and FID.} Each point is one SiT-S model: a cut of the WordNet hierarchy (blue), its permuted-label control (orange), or a hierarchy of MAE, iBOT-L or DINOv2-L feature clusters (\cref{sec:app-conditioning-representations}). Lines join the cuts of one hierarchy, and the black point marks the shared unconditional model. Path stretch on pixels (\cref{eq:app-path-stretch-discrete}) is measured directly on training images, along straight paths between nearby images that share a condition, before any training. (a) Median generator JE per output dimension on 100,000 noises, using 20 Euler steps and eight Rademacher probes. (b) FID on 50,000 samples.}
    \label{fig:app-wordnet-path-stretch}
\end{figure}

\Cref{fig:app-wordnet-path-stretch} compares path stretch on pixels with median generator JE and FID for every SiT-S model of \cref{fig:conditioning-endpoint-je,fig:app-conditioning-representations}. From depth 0 to 16, WordNet path stretch falls from $67.2$ to $51.1$, median JE from $1.083$ to $1.029$, and FID-50K from $96.3$ to $66.3$. The clusters of MAE, iBOT-L and DINOv2-L features follow the same pattern (\cref{sec:app-conditioning-representations}). With permuted labels, path stretch stays between $67.0$ and $67.7$, and JE and FID barely change. Since the permuted control keeps the number and size of the conditions, the decrease comes from which images a conditioning groups together.

\subsection{Additional representation models for conditioning}
\label{sec:app-conditioning-representations}

We extend the conditioning experiment in \cref{sec:conditioning} to nested clusters of features from frozen MAE~\cite{he2022masked} (MAE-640 from~\citep{deng2026drifting}), iBOT ViT-L/16~\citep{zhou2021ibot}, and DINOv2 ViT-L/14~\citep{oquab2023dinov2} encoders to see whether the correlation between finer-grained conditioning and lower FID still holds for different conditioning methods. To do so, we fit K-means with 1,000 clusters (the leaf node level) and merge their centroids by count-weighted Ward linkage (the intermediate levels), taking nested cuts at the same condition counts as WordNet. The hierarchies match WordNet's condition counts. We train a separate SiT-S/2 for each partition with the same 400K-update budget, using the cluster index as the condition (not the centroid features) and following the same training setup as \cref{sec:conditioning} and \cref{sec:app-wordnet-details}, evaluated at the same sample counts as \cref{fig:conditioning-endpoint-je} (100K noises for JE and 50K samples for FID).

Finer conditioning generally lowers both median JE and FID, while random assignments remain nearly flat (\cref{fig:app-conditioning-representations} (a), (b)). In addition, the median JE--FID plot in \cref{fig:app-conditioning-representations} (c) shows that the correlation holds across different conditions, including supervised labels (WordNet) and features from self-supervised learning methods (MAE, DINOv2, and iBOT).

\paragraph{Path stretch across conditioning hierarchies.}
We measure path stretch on pixels for each learned hierarchy with the protocol in \cref{sec:app-wordnet-details} (\cref{fig:app-wordnet-path-stretch}). For the learned hierarchies, a query draws from the available references when its condition has fewer than 512 candidates. Restricting the analysis to queries with all 512 references preserves the rankings in \cref{tab:app-conditioning-path-stretch-learned}.

As the cuts become finer, path stretch and FID decrease at every cut for WordNet and all three learned hierarchies. Median generator JE follows the same ordering except for iBOT, where it rises from $1.009$ to $1.014$ at the finest cut. With permuted labels, path stretch stays close to the unconditional value of $67.2$.

\begin{table}[H]
\centering
\caption{\textbf{Path stretch across conditioning hierarchies.} Spearman correlations compare stretch with median generator JE (100K noises) and FID-50K across the five cuts in each row.}
\label{tab:app-conditioning-path-stretch-learned}
\footnotesize
\setlength{\tabcolsep}{3.25pt}
\begin{tabular}{@{}lrrrrrrr@{}}
\toprule
 & \multicolumn{5}{c}{Path stretch by condition count} & \multicolumn{2}{c}{Spearman $\rho$} \\
\cmidrule(lr){2-6}\cmidrule(l){7-8}
Hierarchy & 25 & 115 & 252 & 589 & 1{,}000 & JE & FID \\
\midrule
WordNet  & 64.2 & 61.4 & 57.9 & 54.7 & 51.1 & $1.00$ & $1.00$ \\
Permuted & 67.7 & 67.6 & 67.0 & 67.0 & 67.2 & $-0.50$ & $0.30$ \\
MAE      & 61.6 & 58.5 & 56.0 & 52.6 & 51.3 & $1.00$ & $1.00$ \\
iBOT-L   & 61.1 & 58.2 & 56.5 & 54.0 & 53.0 & $0.90$ & $1.00$ \\
DINOv2-L & 62.5 & 59.6 & 57.2 & 53.6 & 52.0 & $1.00$ & $1.00$ \\
\bottomrule
\end{tabular}
\end{table}

\section{Low-JE noises lock in earlier}\label{sec:decision-time}

Prior work describes mode selection during diffusion sampling as symmetry breaking~\cite{raya2023symmetry}, speciation~\cite{biroli2024dynamical}, or a phase transition in hierarchical data~\cite{sclocchi2025phase}. Related work identifies critical time windows when particular features emerge~\cite{li2024critical}. \citet{sakamoto2026geometry} relate such transitions to non-unique projections onto the data manifold. 

\begin{figure}[!t]
  \centering
  \includegraphics[width=\columnwidth]{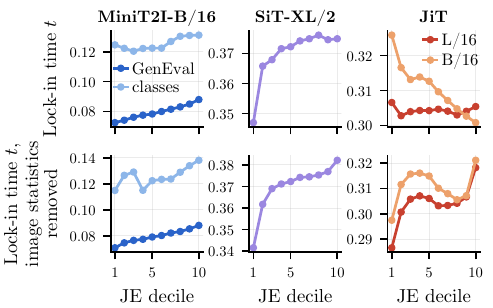}
\caption{\textbf{Jacobian energy and lock-in time across models.}
Mean lock-in time by Jacobian-energy decile, ranked within each prompt or class.
Top row: raw Jacobian energy. Bottom row (image statistics removed): Jacobian energy after removing simple image statistics, namely contrast, coarse contrast, detail, brightness and saturation, as in the text.
Lock-in cutoff is set as DreamSim score of $0.2$ ($0.5$ for SiT-XL/2). MiniT2I uses all 553 GenEval prompts with 200 noises each; SiT and JiT use all 1{,}000 classes with 100 noises each.}
  \label{fig:models}
\end{figure}

Here, we analyze how the lock-in time relates to the starting noise.
We do this on three flow model types:
MiniT2I-B/16~\cite{minit2i}, a pixel-space text-to-image model, on all 553 GenEval prompts~\cite{ghosh2023geneval} with 200 noises each;
SiT-XL/2~\cite{ma2024sit}, a latent-space class-conditional ImageNet model;
and JiT-B/16 and JiT-L/16~\cite{jit}, pixel-space class-conditional ImageNet models that, like MiniT2I, predict the clean image directly.
For SiT and JiT we use all 1{,}000 ImageNet classes with 100 noises each. All models are sampled without guidance.
For every noise we record its Jacobian energy and its lock-in time, the first point of sampling after which the model's estimate of the final image stays close to the image it produces. Concretely, the model's estimate is its prediction of the clean image, $\mathbb{E}[x_1\mid x_t]$, read at every step of the sampler's time grid ($t$ runs from $0$ at the noise to $1$ at the image), and the lock-in time is the first $t$ after which its DreamSim distance to the final image stays below the cutoff ($0.2$; $0.5$ for SiT-XL/2). Jacobian energy is compared only between noises of the same prompt or class, since its level differs between conditions.

\begin{figure*}[p]
        \centering
        \captionsetup{skip=3pt}
        \newcommand{\formationGrid}[3]{%
            \begin{tikzpicture}[x=.000599315\textwidth,y=-.000599315\textwidth,
                                every node/.style={inner sep=0pt,font=\fontfamily{cmr}\selectfont}]
                \node[anchor=north west] at (0,0) {#1};
                \fill[white] (0,0) rectangle (1460,137);
                \fill[white] (81,140) rectangle (215,994);
                \node at (830,34) {\bfseries #2};
                \foreach \timepoint [count=\i from 0] in {0.00,0.02,0.04,0.06,0.08,0.10,0.20,0.50}
                    \node at (284+136.4*\i,113) {\footnotesize $t=\timepoint$};
                \node at (1375,113) {\footnotesize\bfseries final};
                \foreach \row/\energy in {#3} {%
                    \ifnum\row<550 \definecolor{rowink}{HTML}{304FA9}\else \definecolor{rowink}{HTML}{B54516}\fi
                    \node[anchor=west,text=rowink] at (85,\row) {\scriptsize JE \energy};}
            \end{tikzpicture}}
        \formationGrid{\includegraphics[width=.875\textwidth]{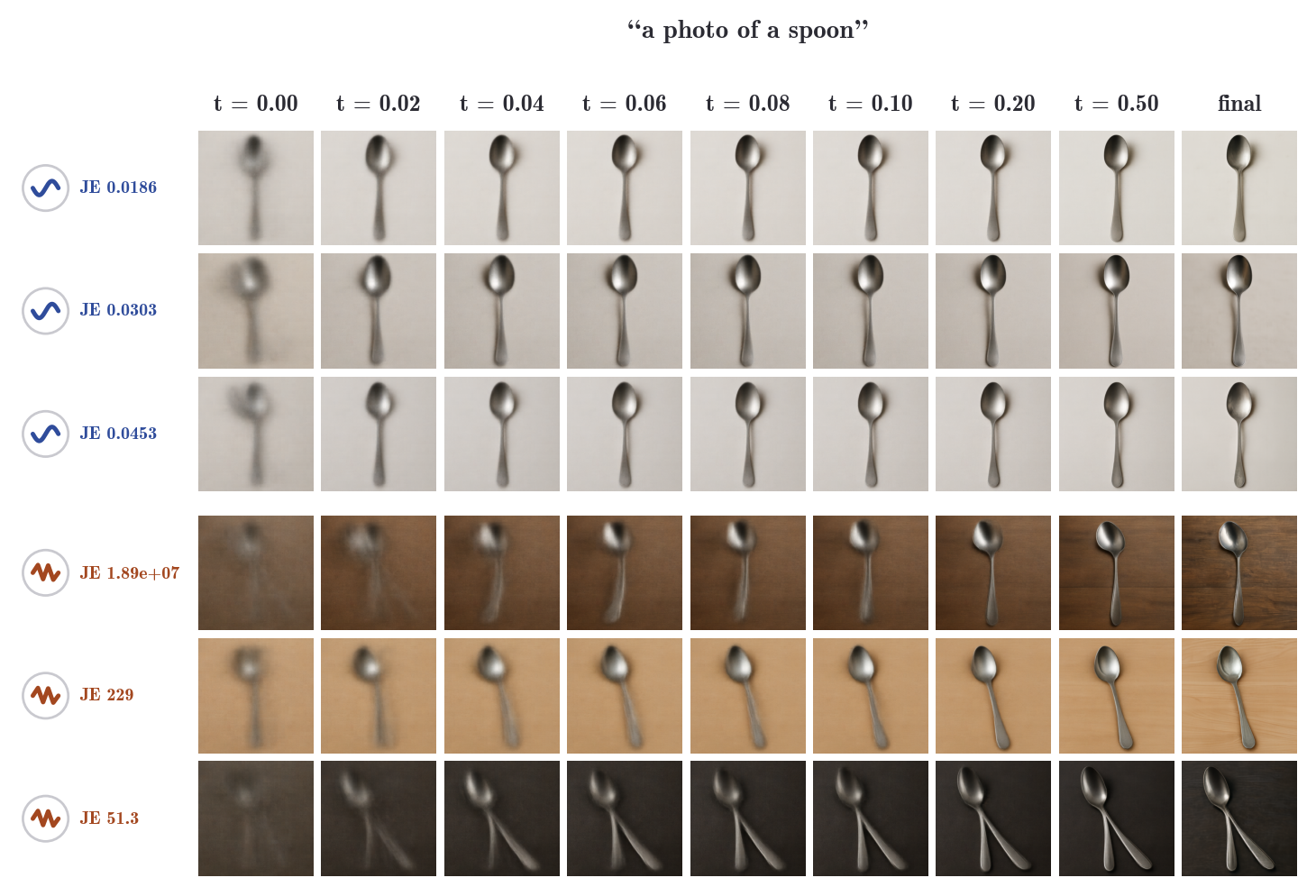}}{``a photo of a spoon''}{209/0.0186,345/0.0303,481/0.0453,635/1.89e7,772/229,908/51.3}\par
        \formationGrid{\includegraphics[width=.875\textwidth]{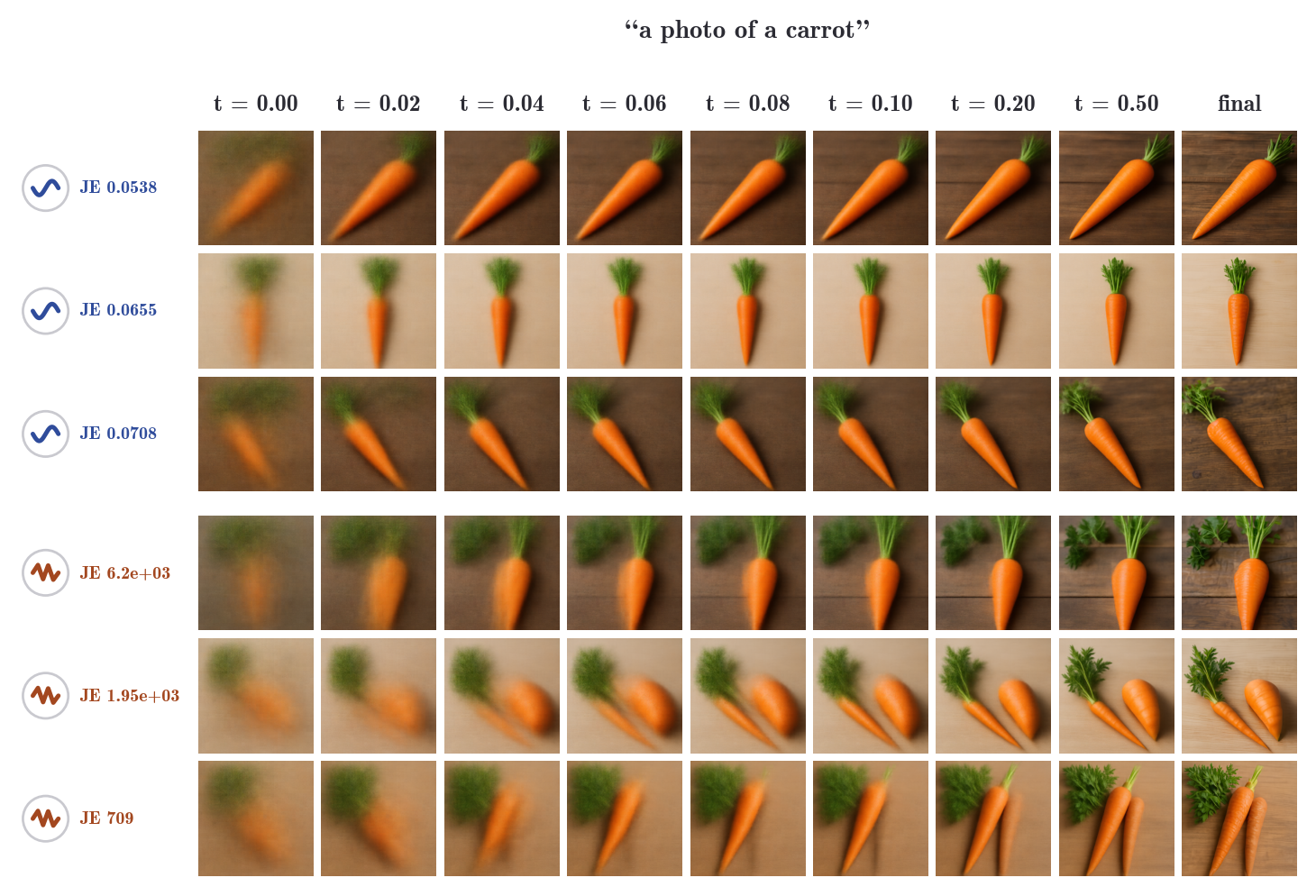}}{``a photo of a carrot''}{209/0.0538,345/0.0655,481/0.0708,635/6.2e3,772/1.95e3,908/709}
        \caption{\textbf{High-energy noises settle later.} MiniT2I-B/16~\cite{minit2i} results on two GenEval prompts (100 Euler steps, no guidance, $512\times512$). Each row follows one noise at increasing sampling time $t$. We show the three noises with the lowest and highest Jacobian energy among 200.
    High-energy noises lock in later. They tend to give less typical layouts or overlapping alternatives (two carrots or spoon orientations).}
        \label{fig:lockin-examples}
    \end{figure*}

We observe different behaviors across models, shown in \cref{fig:models} (top row). For MiniT2I, the lock-in time rises steadily with Jacobian energy. \Cref{fig:lockin-examples} shows what this looks like for MiniT2I. Low-energy noises fix the object's shape and position within the first few steps, while high-energy noises stay blurred longer or show competing alternatives, such as two carrots or two spoon orientations. The link between lock-in time and Jacobian energy of initial noises is weaker for SiT-XL/2. There, the lowest decile settles early. JiT shows no rise; it even falls for B/16. 

Part of this difference in behavior comes from how Jacobian energy is measured: in the output's own units. In pixel space, the same nudge to the noise changes a high-contrast image by more pixel units: if a map produced an image with twice the contrast, every pixel would move twice as far and its Jacobian energy would be four times larger, although that image was no harder to form.

After removing simple image statistics, lock-in time tends to increase with Jacobian energy in every model: higher-energy noises lock in later (\cref{fig:models}, bottom row). To remove these statistics, we compute five traits of each final image: contrast (standard deviation of the grayscale image), coarse contrast (standard deviation of $16\times16$-pixel block means), detail (mean absolute Laplacian of the grayscale image), brightness (mean grayscale value), and saturation (mean over pixels of the max-minus-min color channel). Within each condition (prompt or class), we rank-transform JE and the five traits and linearly regress JE on the traits. The residual is the part of JE that the traits do not explain.
We then sort the samples of each prompt or class into deciles of this residual, compute the mean lock-in time per decile, and average the result over prompts or classes (bottom row).

\FloatBarrier

\end{document}